\PassOptionsToPackage{
    hyperfootnotes=false,
    bookmarks=true,
    bookmarksnumbered=true,
    bookmarksopen=true,
    bookmarksopenlevel=2
}{hyperref}
\documentclass[a4paper,fleqn]{cas-sc}

\usepackage[numbers,sort&compress]{natbib}
\usepackage{amsmath,amssymb}
\usepackage{graphicx}
\usepackage{tabularx}
\usepackage{array}
\usepackage{multirow}
\usepackage{xcolor}
\usepackage{float}
\floatstyle{ruled}\newfloat{algorithm}{tbp}{loa}\floatname{algorithm}{Algorithm}

\newtheorem{proposition}{Proposition}
\newtheorem{corollary}{Corollary}

\newproof{pf}{Proof}
\newcommand{\Neff}{N_{\mathrm{eff}}}
\newcommand{\ind}{\mathrm{I}}

\hypersetup{hypertexnames=false}
\ExplSyntaxOn
\cs_new_eq:NN \guardrails_print_orcid: \printorcid
\cs_set_protected:Npn \printorcid
  { \seq_if_empty:NF \g_stm_orcid_seq { \guardrails_print_orcid: } }
\ExplSyntaxOff

\begin{document}
\def\floatpagepagefraction{1}
\def\textpagefraction{.001}

\shorttitle{Guardrails against herding and oscillation of LLM-based IoT agents}
\shortauthors{H. Zhang et al.}

\title [mode = title]{Guardrails against herding and oscillation of large language model home energy agents in IoT demand response}

\author[1]{Hanwen Zhang}

\author[1]{Dusit Niyato}
\cormark[1]
\ead{dniyato@ntu.edu.sg}

\author[1]{Yinqiu Liu}

\author[2]{Wei Zhang}

\affiliation[1]{organization={College of Computing and Data Science, Nanyang Technological University},
            addressline={50 Nanyang Avenue},
            postcode={639798},
            country={Singapore}}

\affiliation[2]{organization={Information and Communications Technology Cluster, Singapore Institute of Technology},
            country={Singapore}}

\cortext[1]{Corresponding author}

\begin{abstract}
Large language model (LLM)-based Internet of Things (IoT) agents can schedule home electricity consumption based on dynamic prices, operating constraints of energy consumption units, and user preferences. However, when many homes use similar LLMs, their IoT agents can exhibit suboptimal behaviors. Under time-of-use pricing, simultaneous consumption scheduled by the IoT agents can create a new demand peak. Under real-time pricing, the peak can fluctuate between hours on consecutive days. To mitigate these effects, this paper proposes guardrails for IoT agents on home energy gateways. First, we measure how each IoT agent selects among equally priced hours and responds to energy price changes. We use these measurements to analyze the stability of price feedback and the effect on aggregate demand. Second, we develop gateway controls that randomize EV charging among schedules of similar cost and regulate how often agents revise their plans. Third, we evaluate these controls in a software testbed with 100 simulated homes and schedules generated by two LLMs. Under time-of-use pricing, randomizing EV charging among schedules of similar cost reduces the mean daily peak demand by 13\% to 31\% without increasing the mean household energy cost. The randomization and replanning controls require no LLM retraining and take approximately 14 and 3~$\mu$s per schedule, respectively, in our Python implementation.
\end{abstract}

\begin{highlights}
\item LLM-based IoT agents schedule energy consumption units for demand side management
\item Shared preferences can concentrate EV charging in the first off-peak hour
\item Probe prompts measure the IoT agent behavior that drives the aggregate demand
\item IoT guardrails randomize consumption and limit how often schedules change
\item Limiting revisions cut the Haiku peak by 36\% under real-time pricing with DER
\end{highlights}


\begingroup
\hfuzz=118pt
\maketitle
\endgroup

\section{Introduction}\label{sec:intro}

Residential demand response enables homes to shift electricity use to periods of lower demand or lower prices. In 2024, global electric car sales exceeded 17 million units, representing more than 20\% of new car sales \cite{iea2025gevo}. Home energy gateways in the Internet of Things (IoT) can support demand response by scheduling deferrable loads such as electric vehicle (EV) charging, home appliances, heating and cooling, and water heating in response to aggregator signals \cite{siano2014,muratori2016}. A gateway connects the smart meter, the consumption units, and the aggregator, and it can host an IoT agent built on a large language model (LLM) \cite{khatiwada2025iotllm}. Such an LLM-based IoT agent can translate the instructions of a resident into consumption actions \cite{king2024sasha}.

Existing studies on residential demand response mainly address home scheduling and network coordination. Game-theoretic and decentralized scheduling methods shift flexible loads in response to common electricity prices \cite{mohsenianrad2010,gan2013,voice2011}. Aggregators use real-time pricing (RTP) \cite{roozbehani2012}, capacity signals, and dynamic operating envelopes to limit the resulting network loading \cite{petrou2021doe,liu2022oe}. Recent studies have also applied LLM-based agents to home appliance scheduling \cite{elmakroum2025,jonah2026}, and coordination among prosumers \cite{decurto2026}. However, the feasibility of each home schedule alone does not ensure that the aggregate demand remains within the power supply limit.

The underlying LLM of an IoT agent, referred to as the backbone, can affect the aggregate demand as follows. Suppose that the off-peak tariff starts at 23:00 and remains constant overnight. An IoT agent can minimize EV charging costs by selecting any feasible block within this period. If the backbone favors the earliest block, many EVs start charging at 23:00. We refer to this concentration of start times as \emph{herding}. Previous studies have shown that a common tariff can create a rebound peak at the start of the off-peak period \cite{muratori2016}.

A different problem arises when prices depend on the previous day's demand \cite{roozbehani2012}. A high load in one hour raises the price for that hour on the following day. If many IoT agents switch to a cheaper hour, the peak shifts to that hour and may shift back the next day. The extent of this oscillation depends on how strongly IoT agents respond to price differences and how often they revise their schedules.

A home energy gateway based on IoT agents can modify the consumption schedule. This approach follows the principle of safety filtering in learning-based control \cite{wabersich2023filters}. It requires no retraining of the IoT agents and can operate with existing tariffs, capacity messages, and operating envelopes. Since the gateway already receives the aggregator signals and sends setpoints to the consumption units, the guardrails should require no additional communication.

The design of IoT agent guardrails raises three questions. How can the aggregator estimate the impact of an IoT agent on the aggregate demand from its responses to scheduling requests? How much can the IoT agent reduce peak demand while limiting the increase in the user energy cost? How do these controls compare with capacity messages and operating envelopes when homes have distributed energy resources (DER)?

To address these questions, this paper develops and evaluates three IoT agent guardrails for demand response. The main contributions are summarized as follows.
\begin{itemize}
\item We model the collective impact of LLM-based IoT agents on aggregate demand. We use controlled prompts to measure how each backbone resolves energy price ties, i.e., how it chooses among hours with the same price, responds to price differences, and retains a previous schedule. We then analyze price feedback, aggregate load variability, and the allocation of the shared supply capacity.
\item We design lightweight guardrails for IoT agents. The diversity guardrail (G1) randomizes EV charging times subject to the constraint on the additional charging cost. Then, the replanning-rate guardrail (G2) accepts proposed schedule changes with a specified probability. We relate this probability to the limiting change in load share in a two-slot model. Next, the envelope guardrail (G3) enforces local import and export power limits. For each guardrail, we compare an instruction in the prompt (soft guardrail) with local enforcement at the gateway (hard guardrail). The hard guardrails use only local data and hence they are lightweight.
\item We conduct closed-loop evaluation in an IoT testbed. The software testbed connects 100 simulated home gateways, rooftop photovoltaic (PV) systems, batteries, and electric water heaters to a shared power supply model. We conduct simulation runs with IoT agents built on LLM backbones, numerical controllers, and traditional demand response methods. We compare the effects of the guardrails and aggregator messages on peak demand, supply overloads, user energy cost, energy delivery, and the processing time of G1 and G2.
\end{itemize}

The remainder of this paper is organized as follows. Section~\ref{sec:related} reviews related work. Section~\ref{sec:model} presents the system model. Section~\ref{sec:agent} describes the LLM-based IoT agent and its guardrails. It also formulates the guardrail design problem. Section~\ref{sec:theory} analyzes the effect of scheduling decisions on the aggregate demand and derives the guardrail design conditions. Section~\ref{sec:exp} reports the case studies, and Section~\ref{sec:concl} concludes the paper.

\section{Related work}\label{sec:related}

\subsection{IoT home energy management and demand response}
Home energy management systems schedule appliances, EV chargers, and thermostats subject to home operating constraints. Demand response programs use prices or direct requests to adjust these schedules \cite{albadi2008,siano2014,muratori2016}. When homes share supply costs, game-theoretic scheduling can reduce the peak-to-average demand ratio at equilibrium \cite{mohsenianrad2010}. Iterative price updates can also coordinate decentralized EV charging to fill periods of low demand \cite{gan2013}. Reinforcement learning (RL) controllers learn home schedules from repeated interaction with prices and loads \cite{vazquezcanteli2019review}.

The response to a common price signal depends on the scheduling rule. Common prices can synchronize battery charging and create new peaks \cite{voice2011}. Uncoordinated EV charging can increase residential peak demand and distribution losses \cite{clementnyns2010,muratori2018}. Pricing based on past demand can further increase load variability \cite{roozbehani2012}. These analyses rely on specified control rules. For LLM-based IoT agents, we estimate the relevant scheduling behavior from observed decisions.

\subsection{LLM-based IoT agents for energy management}
LLMs have been integrated with IoT systems for device control, data interpretation, and user interaction \cite{khatiwada2025iotllm}. In smart homes, an LLM can map goals stated in natural language, such as saving energy, to actions on the devices \cite{king2024sasha}. At the home level, LLMs have been used to coordinate three appliances under day-ahead pricing \cite{elmakroum2025} and to submit proposed schedules to a validation tool \cite{jonah2026}. At the community level, LLM prosumer agents collectively drew too much energy from a shared reserve \cite{bracalesyrnikov2026}. In a simulation of 100 EV users, discharging incentives delayed charging and created a new station peak \cite{sun2025ev}. A recent benchmark compared LLM dispatch and reinforcement learning controllers on the same feeder under matched operating conditions \cite{wang2026drbench}. This paper considers a population of IoT agents that share one backbone, uses measured scheduling decisions to select gateway control parameters, and evaluates the effects on the shared power supply.

\subsection{Correlated decisions of AI agents}
When many decision makers use the same algorithm, their choices can become more uniform and reduce social welfare \cite{kleinberg2021}. Experiments with LLM agents have shown herding and cascading responses \cite{hashemi2026}, as well as the emergence of shared conventions and collective biases \cite{ashery2025}. In IoT-based demand response, the physical effect of common decisions can be measured directly through simultaneous device operation and the loading of the shared supply.

\subsection{Safety layers and operating envelopes}
Safety filters use reachability analysis, control barrier functions, or predictive control to limit changes to the proposed control input \cite{wabersich2023filters}. In LLM applications, programmable guardrails constrain dialogue \cite{rebedea2023nemo}. For power supply networks, dynamic operating envelopes specify import and export limits for individual prosumers \cite{petrou2021doe,liu2022oe}. Great Britain also requires smart charge points to apply a randomized delay to scheduled charging \cite{uk2021smartcharge}. Our design addresses the aggregate effect of many individually feasible schedules. We use the measured response of each backbone to determine how changes in scheduling affect the shared supply.

\section{System model}\label{sec:model}

\begin{figure}[pos=htbp]
\centering
\includegraphics[width=\textwidth]{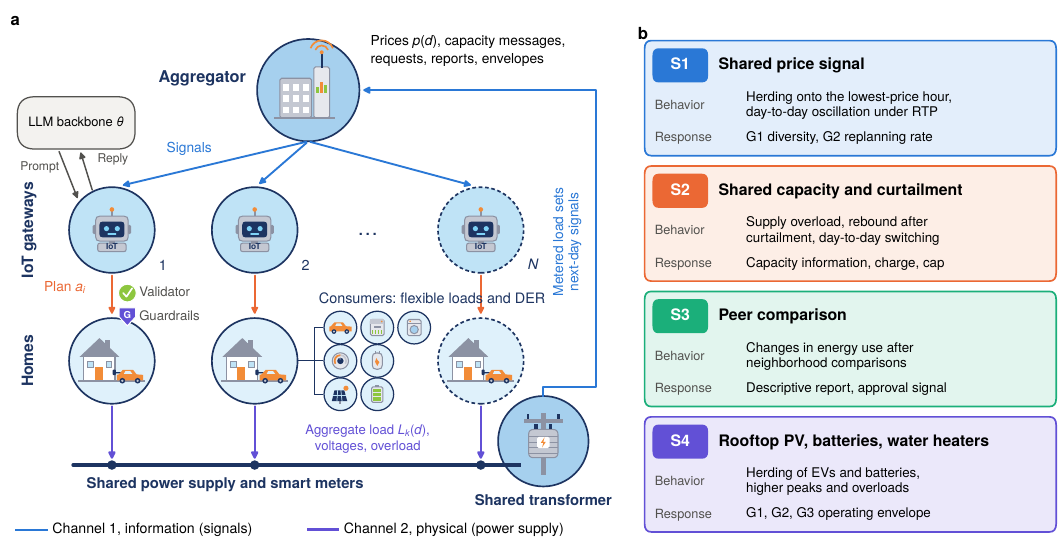}
\caption{IoT-based demand side management system, following the home energy management architecture of \cite{siano2014,muratori2016} with LLM-based IoT agents \cite{khatiwada2025iotllm,king2024sasha}. (a) The aggregator sends daily signals to $N$ home energy gateways. The LLM-based IoT agent on each gateway generates a schedule, validates the response, and applies the enabled guardrails before dispatching the consumption loads. Smart meters provide hourly measurements for the next pricing cycle. The homes share information through the aggregator (channel 1) and receive energy from the same supply (channel 2). (b) Aggregator signals S1--S4 \cite{roozbehani2012,schultz2007,petrou2021doe}, associated scheduling behavior, and control options.}
\label{fig:system}
\end{figure}

Fig.~\ref{fig:system}a shows the IoT architecture, which consists of the aggregator, the home energy gateways with their IoT agents, the LLM backbone, the consumption units, and the smart meters. This section models the shared power supply, the home loads, and the aggregator signals.

\subsection{System overview}
A shared power supply, i.e., a distribution transformer, serves $N$ homes indexed by $i\in\{1,\dots,N\}$ \cite{siano2014}. Each home has a gateway that hosts an LLM-based IoT agent and schedules the consumption units \cite{khatiwada2025iotllm}. The scheduling horizon comprises $D$ days indexed by $d\in\{1,\dots,D\}$. Each day consists of $K$ slots indexed by $k\in\mathcal K=\{1,\dots,K\}$, each of duration $\Delta t$, where $K\Delta t$ is one day. The scheduling period starts at hour $k_0$ and ends at the same time the following day.

The IoT agents interact through two channels \cite{roozbehani2012}. In the information channel, the smart meters send the demand to the aggregator, and the aggregator sends its signals to the gateways. In the physical channel, the home loads contribute to the total power from the shared supply.

\subsection{Timescale separation and system settings}
The model uses two timescales. In one day, the aggregator updates its signals, i.e., the electricity prices, capacity messages, curtailment requests, peer reports, and operating envelopes (Section~\ref{sec:aggregator}), and each IoT agent schedules its consumption loads \cite{mohsenianrad2010,roozbehani2012}. Consumption load operation, power flow calculations, and metering are executed in each slot of duration $\Delta t$ \cite{thurner2018}.

We consider the following settings. First, IoT agents do not communicate directly. Second, the backbone and the model are fixed. Third, the aggregator can forecast inflexible demand and PV generation when calculating operating envelopes \cite{petrou2021doe,liu2022oe}. Fourth, loads operate at a constant power factor. Fifth, users specify their tasks before scheduling and retain the same requirements throughout the day.

\subsection{Consumption units and home loads}
Each home has a fixed load and a heating and cooling system \cite{nweye2025}. Moreover, flexible loads may include an EV charger, a dishwasher, and a washer and dryer. In the DER scenarios, some homes also have rooftop PV systems with batteries or electric water heaters. The task list $\tau_i(d)$ specifies which consumption units must operate on day $d$ and their allowable operating windows.

Home $i$ requires $E_i(d)$ kWh of EV charging energy within the plug-in window $\mathcal W^{\mathrm{ev}}_i$ \cite{muratori2018,clementnyns2010}. For a charger rated at $r_i$ kW, the IoT agent schedules $n_i(d)=\lceil E_i(d)/(r_i\Delta t)\rceil$ slots and distributes the required energy equally among the slots. Each dishwasher or laundry cycle starts within its allowable window and runs at rated power for a fixed duration \cite{mohsenianrad2010}. The thermostat offset $\delta_i(d)\in\{-g,\dots,g\}$ $^\circ$C is the daily setting, where $g$ is the maximum absolute offset.

The total electrical load of home $i$ in slot $k$ of day $d$ is
\begin{equation}\label{eq:load}
\psi_{i,k}(d)=\ell^{\mathrm f}_{i,k}(d)+\phi_{i,k}(d)\,\ell^{\mathrm h}_{i,k}(d)+x_{i,k}(d),
\end{equation}
where $\ell^{\mathrm f}_{i,k}(d)$ and $\ell^{\mathrm h}_{i,k}(d)$ denote the fixed load and the heating and cooling load, respectively. The factor $\phi_{i,k}(d)=1-\chi\,\delta_i(d)$ accounts for the daily thermostat adjustment, where $\chi$ is the fractional change in heating and cooling demand per degree of offset. The curtailment prompt also allows an additional offset of 0 to 4~$^\circ$C during the event (Supplementary Section~S2.4). The term $x_{i,k}(d)$ includes EV charging, appliance operation, water heating, and battery charging.

The battery stores $S_{i,k}\in[0,\bar S_i]$ kWh, where $\bar S_i$ is its capacity, and $\sigma\in(0,1]$ denotes both its charging and its discharging efficiency. Its energy evolves as $S_{i,k+1}=S_{i,k}+\sigma P^{\mathrm{ch}}_{i,k}\Delta t-P^{\mathrm{dis}}_{i,k}\Delta t/\sigma$, where $P^{\mathrm{ch}}_{i,k}$ is the charging power and $P^{\mathrm{dis}}_{i,k}$ is the discharging power. In a charging hour, the battery charges at the largest allowable power, using the PV surplus first and then the grid power. In a discharging hour, it supplies the home and never exports, which follows the self-consumption mode of home batteries \cite{petrou2021doe}. 

The water heater stores thermal energy $Q_{i,k}\in[0,\bar Q_i]$ kWh, which evolves as $Q_{i,k+1}=Q_{i,k}+P^{\mathrm{wh}}_{i,k}\Delta t-Q^{\mathrm{dr}}_{i,k}$, where $P^{\mathrm{wh}}_{i,k}$ includes scheduled and backup heating power and $Q^{\mathrm{dr}}_{i,k}$ is the hot-water draw. During a scheduled heating period, the heating element operates until the tank reaches its thermal storage capacity. If a draw empties the tank, a backup thermostat heats the deficit in the same hour. The net load of home $i$ is
\begin{equation}\label{eq:net}
\ell^{\mathrm n}_{i,k}(d)=\psi_{i,k}(d)-P^{\mathrm{pv}}_{i,k}(d)-P^{\mathrm{dis}}_{i,k}(d)+P^{\mathrm{cur}}_{i,k}(d),
\end{equation}
where $P^{\mathrm{pv}}_{i,k}(d)$ is the PV output, and $P^{\mathrm{cur}}_{i,k}(d)\geq0$ is the PV power curtailed above the export limit. The net load is negative when the home exports. Without DER, $\ell^{\mathrm n}_{i,k}(d)=\psi_{i,k}(d)$.

\subsection{Aggregator}\label{sec:aggregator}
In our model, the aggregator updates its signals once per day using the previous day's meter readings. Fig.~\ref{fig:system}b groups these signals into four categories.

\textbf{Electricity prices (S1).} Under time-of-use (TOU) pricing, the tariff is $p^{\mathrm{off}}$ USD/kWh in off-peak slots $\mathcal K^{\mathrm{off}}\subset\mathcal K$, $p^{\mathrm{pk}}$ USD/kWh in peak slots $\mathcal K^{\mathrm{pk}}\subset\mathcal K$, and $p^{\mathrm{sh}}$ USD/kWh in the remaining slots, where $p^{\mathrm{off}}<p^{\mathrm{sh}}<p^{\mathrm{pk}}$. Under RTP, the price in slot $k$ depends on the previous day's aggregate net demand according to
\begin{equation}\label{eq:rtp}
p_k(d)=\max\left\{p^{\mathrm{fl}},\;\bar p-\alpha+\alpha\,\frac{L_k(d-1)}{\bar L(d-1)}\right\},\qquad \bar L(d-1)=\frac{1}{K}\sum_{k=1}^{K}L_k(d-1),
\end{equation}
where $L_k(d)$ is the aggregate net demand of Eq.~(\ref{eq:agg}) below, $\bar L(d-1)>0$ is the previous day's mean net demand, $\alpha$ USD/kWh is the price slope, $\bar p$ USD/kWh is the mean price before applying the floor, and $p^{\mathrm{fl}}>0$ USD/kWh is the price floor. This rule builds on models of price-responsive demand \cite{roozbehani2012,mohsenianrad2010}. However, the proposed model and guardrails are also applicable to other types of demand.

\textbf{Capacity management and curtailment (S2).} The aggregator can report the supply capacity, i.e., the transformer rating, and the previous day's peak demand. Under a capacity charge, it identifies the previous day's overloaded hours and charges an additional $s$ USD/kWh for energy imports during overloaded hours. Under an aggregate power cap, it curtails EV charging in proportion to each home's EV load whenever demand exceeds the supply capacity. The aggregator can also request a specified percentage reduction in evening demand.

\textbf{Peer reports (S3).} Each report compares the home's electricity use on the previous day with the neighborhood average \cite{schultz2007}. We also report the mean use of the most efficient fraction $\nu^{\mathrm{peer}}$ of homes.

\textbf{Operating envelopes (S4).} The aggregator sends each gateway the operating limits used by the envelope guardrail G3 (Section~\ref{sec:guard}) \cite{petrou2021doe,liu2022oe}. To determine the import limit, it forecasts the inflexible net load on phase $\varphi$. The available capacity $H_{\varphi,k}$ and the corresponding import limit $e^{+}_{i,k}$ are
\begin{equation}\label{eq:doe}
H_{\varphi,k}=\max\Big\{0,\;\xi\,\frac{C}{3}-\sum_{i\in\mathcal N_\varphi}\big(\ell^{\mathrm f}_{i,k}+\ell^{\mathrm h}_{i,k}-P^{\mathrm{pv}}_{i,k}\big)\Big\},\qquad e^{+}_{i,k}=\min\Big\{1,\frac{H_{\varphi,k}}{\sum_{j\in\mathcal N_\varphi}\bar r_j}\Big\}\bar r_i,
\end{equation}
where $\mathcal N_\varphi$ is the set of homes on phase $\varphi$, $C$ is the real-power capacity of the shared supply defined below, and $\xi\in(0,1]$ is the share of the phase capacity allocated by the envelope. The parameter $\bar r_i$ denotes the total rated power of the flexible loads of home $i$ that operate on that day. If a phase has no active flexible loads, its flexible import limits are zero. For the export envelope, in each slot, the aggregator selects a common export limit $e^{-}_{i,k}=e^{-}_{k}$ by choosing the largest value $e^{-}_{k}\in[e^{-}_{\min},e^{-}_{\max}]$ kW per home for which every voltage of the forecast power flow stays at or below $V^{\mathrm{ex}}$ per unit (pu).

\subsection{Shared power supply and smart meters}
The homes receive energy from a shared supply, which we model as single-phase loads on an unbalanced three-phase low-voltage feeder behind one transformer \cite{ieeelvfeeder,thurner2018}. The aggregate net demand is
\begin{equation}\label{eq:agg}
L_k(d)=\sum_{i=1}^{N}\ell^{\mathrm n}_{i,k}(d).
\end{equation}
Household loads operate at a constant power factor $\cos\varphi_0$, and the PV output has a unity power factor. A three-phase power flow has the transformer loading $\varrho_k(d)$ relative to its rating as an output. An hour is overloaded when $\varrho_k(d)>1$, and a voltage violation occurs when a phase voltage leaves the band $[V^{\min},V^{\max}]$ pu \cite{en50160}. We denote by $C$ the real-power capacity of the shared supply. The smart meter of each home is an IoT sensor that reports $\ell^{\mathrm n}_{i,k}(d)$ to the aggregator. We adapt the household cost model of \cite{mohsenianrad2010} to include export credits and aggregator charges. The daily cost is
\begin{equation}\label{eq:bill}
c_i(d)=\sum_{k=1}^{K}p_{i,k}(d)\max\{\ell^{\mathrm n}_{i,k}(d),0\}\Delta t-p^{\mathrm{ex}}\sum_{k=1}^{K}\max\{-\ell^{\mathrm n}_{i,k}(d),0\}\Delta t+c^{\mathrm{msg}}_i(d),
\end{equation}
where $p^{\mathrm{ex}}$ USD/kWh is the export credit, and $c^{\mathrm{msg}}_i(d)$ denotes the capacity charge minus the credit paid when the neighborhood meets a curtailment target.

\section{LLM-based IoT agent and problem formulation}\label{sec:agent}

This section describes the IoT agent that schedules the consumption units of each home, its guardrails, and the closed-loop operation with the aggregator. It then formulates the guardrail design problem.

\subsection{IoT gateway and IoT agent}
Each day, the IoT agent of a home energy gateway receives the aggregator signals \cite{siano2014,khatiwada2025iotllm}, reads the consumption load states and task requirements, and retrieves the previous day's schedule and energy cost. Our IoT agent consists of the planning agent, the LLM backbone, the validator, and the guardrails. The gateway runs the planning agent, the validator, and the guardrails locally. It can also run a local LLM or access an external LLM as the backbone, and it translates the final schedule into the load setpoints \cite{king2024sasha}.

\subsection{Planning agent}
The planning agent constructs a prompt \cite{elmakroum2025,jonah2026} from the observation $o_i(d)=(z_i,\tau_i(d),p_i(d),m_i(d),h_i(d))$. Here, $z_i$ describes the home, $\tau_i(d)$ specifies its tasks, and $p_i(d)=(p_{i,1}(d),\dots,p_{i,K}(d))$ lists the electricity prices. The remaining inputs are the aggregator messages $m_i(d)$ and the previous day's schedule and energy cost $h_i(d)$.

\begin{figure}[pos=htbp]
\centering
\includegraphics[width=\textwidth]{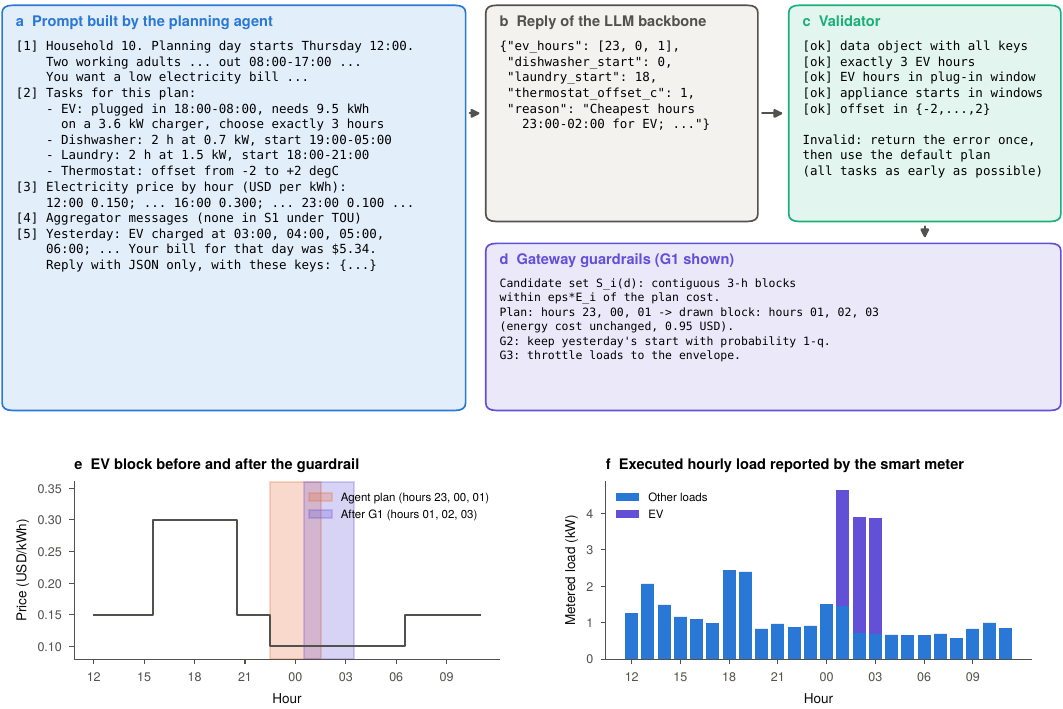}
\caption{Daily scheduling by the IoT agent on a home energy gateway under time-of-use pricing. (a) Five input blocks for a commuter home, i.e., a home whose residents work away from home during the daytime. (b) Response of the LLM backbone as a data object in JSON format. (c) Feasibility checks. (d) Application of guardrail G1. (e) Electricity prices and EV charging schedules before and after guardrail G1. (f) Metered home load after dispatch. The example is from Section~\ref{sec:exp}.}
\label{fig:gateway}
\end{figure}

All IoT agents use the same system prompt, and Supplementary Section S2 gives the full prompts. The IoT agent instructs the backbone to schedule home loads for the next day, satisfy all home constraints, and return a data object. The user prompt presents the five components of $o_i(d)$ in the order shown in Fig.~\ref{fig:gateway}a. For EV charging, it specifies the required number of slots $n_i(d)$. For homes with DER, it also includes the PV forecast, export credit, export limit, battery energy, and stored thermal energy. Only the aggregator messages contain neighborhood information.

\subsection{LLM backbone}
The pretrained LLM backbone $\theta_i$ returns the EV charging slots, appliance start times, and thermostat offset (Fig.~\ref{fig:gateway}b). For homes with DER, the response also specifies battery charging and discharging periods and water heating times. Each response includes an explanation of up to $w^{\max}$ words.

Because the backbone samples its response \cite{ashery2025}, the same observation can produce different schedules. We represent this behavior by a stochastic policy $\pi_{\theta_i}(\cdot\mid o_i(d))$. Although the operator cannot inspect or retrain the policy, the prompts can reveal common scheduling preferences among IoT agents that use the same backbone (Section~\ref{sec:mapping}).

\subsection{Validator}
The validator $\mathcal V$ first verifies that the response contains the data object with all required fields (Fig.~\ref{fig:gateway}c). It then checks that the EV schedule contains exactly $n_i(d)$ distinct slots within $\mathcal W^{\mathrm{ev}}_i$, each appliance starts within its operating window, and the thermostat offset is an integer in $\{-g,\dots,g\}$.

We use a scheduling check similar to that of Jonah et al.~\cite{jonah2026}. If a check fails, our gateway returns the error to the backbone and requests one correction. If the revised schedule also fails, the gateway starts each task at the earliest feasible time and leaves the battery idle. The validator checks the proposed schedule before any gateway limits apply.

\subsection{Guardrails for IoT agents}\label{sec:guard}
After validation, the gateway applies the guardrail $\Gamma$ to obtain the dispatch schedule
\begin{equation}\label{eq:action}
a_i(d)=\Gamma\Big(\mathcal V\big(\pi_{\theta_i}(o_i(d))\big)\Big).
\end{equation}
The hard guardrail modifies the validated schedule or limits the load power at the gateway. It uses locally available data, so it requires no additional coordination rounds and incurs a small computation at the gateway. The soft guardrail adds an instruction to the prompt before validation. Algorithm~\ref{alg:gateway} summarizes the procedure.

\textbf{Diversity guardrail (G1).} The IoT agent constructs a set $\mathcal S_i(d)$ that includes the EV schedule $\mathcal B^{0}_i(d)$ proposed by its backbone and validated in step~2 of Algorithm~\ref{alg:gateway}. The set also includes every contiguous block of $n_i(d)$ slots within $\mathcal W^{\mathrm{ev}}_i$ that costs at most $\epsilon E_i(d)$ more than the proposed schedule, where $\epsilon\geq0$ is the price tolerance in USD/kWh. Formally,
\begin{equation}\label{eq:set}
\begin{aligned}
\mathcal S_i(d)&=\{\mathcal B^{0}_i(d)\}\cup\Big\{\mathcal B=\{k,k+1,\dots,k+n_i(d)-1\}\subseteq\mathcal W^{\mathrm{ev}}_i:\ c^{\mathrm{ev}}_i(\mathcal B)\leq c^{\mathrm{ev}}_i\big(\mathcal B^{0}_i(d)\big)+\epsilon E_i(d)\Big\},\\
c^{\mathrm{ev}}_i(\mathcal B)&=\frac{E_i(d)}{n_i(d)}\sum_{k\in\mathcal B}p_{i,k}(d),
\end{aligned}
\end{equation}
where $c^{\mathrm{ev}}_i(\mathcal B)$ is the cost of charging the required energy equally in the slots of block $\mathcal B$. The IoT agent selects one candidate uniformly at random (Fig.~\ref{fig:gateway}d and \ref{fig:gateway}e). The soft guardrail asks the agent to choose randomly among hours with similar prices.

\textbf{Replanning-rate guardrail (G2).} The IoT agent accepts the schedule that its own backbone proposes for the home on day $d$ in step~2 of Algorithm~\ref{alg:gateway} with probability $q\in(0,1]$. The decision uses no schedule of other IoT agents. Otherwise, it retains the previous day's start times for the EV, appliances, water heater, and battery whenever those times remain feasible. The soft guardrail asks the agent to retain the previous schedule unless a change yields substantial savings.

\textbf{Envelope guardrail (G3).} The aggregator specifies an operating envelope for each home \cite{petrou2021doe,liu2022oe}. In slot $k$, the envelope limits flexible load imports to $e^{+}_{i,k}\geq0$ and PV exports to $e^{-}_{i,k}\geq0$. The hard guardrail limits flexible imports and curtails PV exports above the applicable export limit. If the EV cannot receive all the requested energy in its scheduled slots, the IoT agent allocates the balance to other feasible slots in chronological order, subject to the same limit. The soft G3 prompt lists hourly limits on the combined grid power drawn by the EV charger, water heater and battery. It tells the agent that devices will be throttled to meet these limits and that the charger will deliver any remaining EV energy in the earliest available hours within the plug-in window, subject to the same limits (Supplementary Section~S2.5).

\begin{algorithm}[t]
\caption{Daily scheduling and dispatch by the IoT agent at gateway $i$}\label{alg:gateway}
\small
\textbf{Inputs} \quad Prices $p_i(d)$, messages $m_i(d)$, envelope $e^{\pm}_{i,\cdot}$, tasks $\tau_i(d)$, history $h_i(d)$, tolerance $\epsilon$, and acceptance probability $q$.
\begin{enumerate}
\setlength{\itemsep}{1pt}
\item Construct the prompt from $o_i(d)=(z_i,\tau_i(d),p_i(d),m_i(d),h_i(d))$. Include instructions for any enabled soft guardrails.
\item Request a schedule from the backbone and validate it with $\mathcal V$. If validation fails, request one correction. Use the default schedule if the second response is invalid.
\item If hard guardrail G2 is enabled, draw $u\sim\mathcal U[0,1]$. If $u>q$, retain the previous day's start times wherever feasible.
\item If hard guardrail G1 is enabled and the EV requires charging, form the set $\mathcal S_i(d)$ of Eq.~(\ref{eq:set}) and select a charging block uniformly from this set.
\item Dispatch the setpoints. Under hard G3, limit flexible imports to $e^{+}_{i,k}$ and PV exports to $e^{-}_{i,k}$ in each slot.
\item Store the executed schedule. The smart meter reports $\ell^{\mathrm n}_{i,k}(d)$ for $k\in\mathcal K$.
\end{enumerate}

\end{algorithm}

\subsection{Closed-loop operation}
At the start of day $d$, the aggregator updates its signals using the meter readings from day $d-1$. All IoT agents execute Algorithm~\ref{alg:gateway} simultaneously, without observing the other schedules. Equations~(\ref{eq:load}) and (\ref{eq:net}) determine the home loads, and the power flow calculation gives transformer loading and bus voltages. The aggregator uses the meter readings to calculate the energy costs according to Eq.~(\ref{eq:bill}) and to update the next day's prices and capacity messages. This feedback links scheduling decisions on consecutive days.

\subsection{Problem formulation}\label{sec:problem}
Over $D$ evaluation days, we use four performance measures. The mean daily peak is $\bar P=\frac{1}{D}\sum_{d=1}^{D}\max_{k\in\mathcal K}L_k(d)$. The mean daily overload duration for hourly slots is $\bar O=\frac{1}{D}\sum_{d=1}^{D}\sum_{k\in\mathcal K}\ind(\varrho_k(d)>1)$, where $\ind(\cdot)$ is the indicator function, which equals 1 if its argument is true and 0 otherwise. 

Motivated by work on herding \cite{lakonishok1992}, we define the herding index as the largest fraction of active EVs that start charging in the same slot. On days with at least one charging EV, its value is $H_d=\max_{k\in\mathcal K}n^{\mathrm{st}}_k(d)/N^{\mathrm{act}}(d)$, where $n^{\mathrm{st}}_k(d)$ is the number of the EVs that start charging in slot $k$ and $N^{\mathrm{act}}(d)$ is the number of EVs that charge on day $d$. The same herding index applies to the first heating hour of the water heaters and the first charging hour of the batteries. 

To quantify oscillations, we define the lag-1 load statistic, i.e., the lag-1 autocorrelation of the daily load deviations \cite{box2015}, as
\begin{equation}\label{eq:lag}
A_1=\frac{\sum_{d=2}^{D}\sum_{k=1}^{K}Z_{d,k}Z_{d-1,k}}{\sum_{d=1}^{D}\sum_{k=1}^{K}Z_{d,k}^{2}},\qquad Z_{d,k}=L_k(d)-\frac{1}{D}\sum_{j=1}^{D}L_k(j),
\end{equation}
where $Z_{d,k}$ measures the deviation from the average load in slot $k$. We define $A_1$ for profiles with a nonzero denominator. A negative $A_1$ indicates that the demand above the average in a given slot tends to be followed by the demand below the average in the same slot on the next day, and vice versa.

The vector $\boldsymbol\omega$ collects the settings of the enabled guardrails, namely $\epsilon$ for G1, $q$ for G2 and the envelope $\mathbf e$ for G3. Let $\bar c_i$ and $\bar u_i$ denote the mean daily cost and mean daily undelivered energy of home $i$. In the baseline, the gateway omits all guardrail instructions and applies the identity map $\Gamma(a)=a$ to the schedule returned by the validator. We denote the resulting mean daily cost under the same tariff rule by $\bar c_i^{\mathrm{base}}$. The objective is to minimize a weighted sum of the expected mean daily peak and the expected daily overload duration, subject to user energy cost and energy delivery constraints. We formulate the problem as
\begin{equation}\label{eq:problem}
\begin{aligned}
\min_{\boldsymbol\omega}\quad & \mathbb E\big[\bar P(\boldsymbol\omega)\big]+\lambda\,\mathbb E\big[\bar O(\boldsymbol\omega)\big]\\
\text{s.t.}\quad & \mathbb E\big[\bar c_i(\boldsymbol\omega)-\bar c_i^{\mathrm{base}}\big]\leq \Delta c,\quad \mathbb E\big[\bar u_i(\boldsymbol\omega)\big]\leq \Delta u,\quad i\in\{1,\dots,N\},\\
& a_i(d)\ \text{is from Eq.~(\ref{eq:action}) for every home and day},
\end{aligned}
\end{equation}
where $\lambda>0$ weights overload duration. The two constraints limit the expected cost increase and undelivered energy for each home to $\Delta c$ and $\Delta u$, respectively. Equation~(\ref{eq:problem}) defines the design objective. Section~\ref{sec:theory} derives conditions for individual guardrails, and Section~\ref{sec:exp} compares fixed settings with the corresponding baselines.

\section{Theoretical analysis of closed-loop stability, load variance, and capacity enforcement}\label{sec:theory}

\begin{figure}[pos=htbp]
\centering
\includegraphics[width=\textwidth]{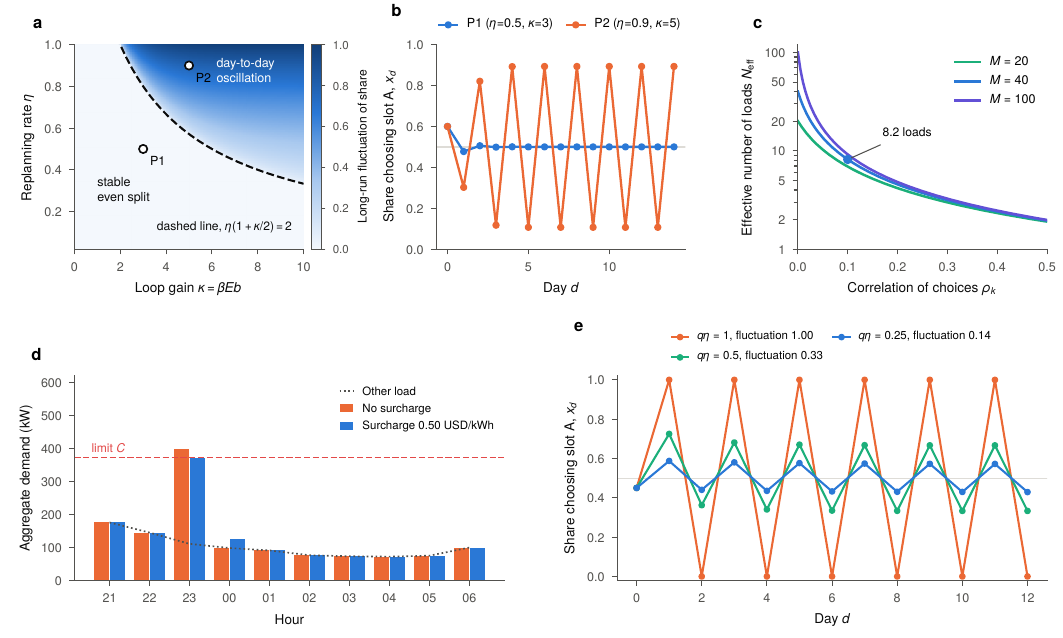}
\caption{Model predictions. (a) Long-run fluctuation of the share of flexible energy in slot A for equal energy requirements in Eq.~(\ref{eq:map}) as the replanning rate $\eta$ and the loop gain $\kappa$ vary. The dashed curve marks the stability boundary of Proposition~\ref{prop:stability}. (b) At P1, the shares converge to an even split, and at P2, they alternate between days. (c) Effective number of independent loads for $M$ flexible loads with equal ratings (Proposition~\ref{prop:corr}). With $M=40$ and $\rho_k=0.1$, $\Neff\approx8.2$. (d) Equilibrium allocations of 40 one-hour charges at 7.2 kW on the base load of the first night of the testbed in Section~\ref{sec:exp} (Proposition~\ref{prop:capacity}). With a surcharge of 0.50 USD/kWh, the allocation remains within the real-power capacity $C$. (e) Slot A share in the deterministic two-slot model under G2 in the greedy limit, with the limiting fluctuations of Corollary~\ref{cor:g2}.}
\label{fig:theory}
\end{figure}

To guide parameter selection without running exhaustive multi-agent LLM simulations, this section develops three tractable analytical models linking individual agent behavior to feeder-level grid dynamics (Fig.~\ref{fig:theory}), i.e., (i) a discrete-time dynamical system model for stability and oscillation under real-time pricing in two slots, (ii) a stochastic aggregation model for quantifying how coincident choices affect mean load and how correlation affects its variance, and (iii) a game-theoretic and envelope-feasibility model for comparing price-based overload penalties with power-limiting envelopes.

\subsection{Black-box behavioral parameterization of LLM policies}\label{sec:mapping}
Since an LLM backbone $\theta$ is a high-dimensional neural network whose internal parameters are inaccessible, we abstract its scheduling policy $\pi_\theta$ into a compact four-parameter behavioral profile, $\Theta_\theta=\{\boldsymbol\varpi_\theta,\beta_\theta,\nu_\theta,\eta_\theta\}$:
\begin{itemize}
\item Tie-breaking distribution ($\boldsymbol\varpi_\theta$): The empirical probability distribution over time slots when multiple feasible schedules have identical electricity costs.
\item Price sensitivity ($\beta_\theta\geq0$): The inverse-temperature (logit slope) parameter measuring how sharply the agent shifts demand toward cheaper slots in response to a price differential.
\item Schedule inertia / retention probability ($\nu_\theta\in[0,1]$): The probability that the agent reuses the previous day's charging block when prices remain tied.
\item Effective replanning rate ($\eta_\theta\in[0,1]$): The fraction of active homes that update their scheduled start times from day $d-1$ to day $d$ under closed-loop operation.
\end{itemize}
We measure $\boldsymbol\varpi_\theta$ and $\nu_\theta$ with probe prompts and use choices at unequal prices to assess the greedy limit of $\beta_\theta$. We measure $\eta_\theta$ in closed-loop runs (Section~\ref{sec:setup}).

In the two-slot model, price sensitivity and the replanning rate determine the stability of price feedback (Proposition~\ref{prop:stability}). G2 changes the probability of accepting a new schedule. Under TOU pricing, shared preferences can concentrate EV starts in one hour even when homes choose independently. Proposition~\ref{prop:corr} distinguishes this concentration from the effect of correlation on load variance. G1 spreads starts across feasible alternatives. Proposition~\ref{prop:capacity} compares a surcharge with the power limits enforced by G3.

\subsection{Closed-loop stability of real-time pricing feedback}
To analyze day-to-day load oscillations, we model the closed-loop interaction between the aggregator's pricing rule and the agent population as a one-dimensional discrete-time dynamical system. Consider two equal-duration off-peak slots, A and B, and let $F=\sum_{i=1}^{N}E_i$ denote the total flexible energy demand across all $N$ homes, where home $i$ requires $E_i>0$ kWh. Let the state variable $x_d\in[0,1]$ represent the fraction of total flexible energy $F$ scheduled into slot A on day $d$ (so slot B receives $1-x_d$). Under linear RTP, the price spread between slots A and B on day $d$ is proportional to the load imbalance on day $d-1$, i.e., $p_{\mathrm A}(d)-p_{\mathrm B}(d)=b(2x_{d-1}-1)$, where $b>0$ is the tariff sensitivity slope.

Each home independently reconsiders its allocation with probability $\eta\in(0,1]$ and otherwise retains it. The observed fraction of changed starts $\eta_\theta$ is a proxy for $\eta$, since reconsideration can leave a start time unchanged. Using the standard discrete-choice logit model \cite{mcfadden1974}, a replanning home chooses slot A with probability $\Lambda(\beta E_i(p_{\mathrm B}(d)-p_{\mathrm A}(d)))$, where $\Lambda(v)=(1+e^{-v})^{-1}$ is the logistic sigmoid function and $\beta\geq0$ is the price sensitivity of an agent. Given the previous share $x$, the expected next share is $f(x)$. Iterating this conditional expectation defines the deterministic two-slot model
\begin{equation}\label{eq:map}
x_d=f(x_{d-1})=(1-\eta)x_{d-1}+\eta\sum_{i=1}^{N}\frac{E_i}{F}\,\Lambda\big(\beta E_ib(1-2x_{d-1})\big),\qquad \kappa=\frac{\beta b}{F}\sum_{i=1}^{N}E_i^2,
\end{equation}
where $\kappa$ defines the dimensionless open-loop gain of the price-response system. Here, $(1-\eta)x_{d-1}$ captures the inertia of non-replanning homes. The second term captures the aggregate shift of replanning homes toward the cheaper slot. The gain depends on the energy-weighted mean $\sum_i E_i^2/F$ of household energy requirements.

\begin{proposition}[RTP closed-loop stability condition]\label{prop:stability}
For any replanning rate $\eta\in(0,1]$ and loop gain $\kappa\geq0$, the dynamical system in Eq.~(\ref{eq:map}) admits a unique equilibrium (fixed point) at the balanced load split $x^\star=1/2$. This equilibrium is locally asymptotically stable if and only if
\[
\eta\Big(1+\frac{\kappa}{2}\Big)\leq2,
\]
and unstable if $\eta(1+\kappa/2)>2$, in which case small perturbations around $x^\star=1/2$ undergo sign-alternating (period-2) amplification.
\end{proposition}
\noindent The proof via linearization and a third-order Taylor expansion at the flip bifurcation boundary $f'(x^\star)=-1$ is provided in Supplementary Section S1.1. Substituting the RTP tariff of Eq.~(\ref{eq:rtp}) (assuming an inactive price floor, balanced inflexible base loads, and two slots of duration $\Delta t$) yields $b=\alpha F/(\Delta t\bar L)$. For $\beta>0$ and $\bar L>0$, solving $\eta(1+\kappa/2)=2$ for $\alpha$ gives the critical tariff slope
\[
\alpha_{\mathrm c}=\frac{(4/\eta-2)\Delta t\bar L}{\beta\sum_{i=1}^{N}E_i^2}.
\]
At fixed $\eta$ and $\beta$, a larger $\sum_i E_i^2$ or a smaller positive $\bar L$ lowers $\alpha_{\mathrm c}$. Flexible storage and rooftop PV can affect these two quantities.

Proposition~\ref{prop:stability} gives the local stability boundary of the two-slot map \cite{elaydi2005}. Small perturbations decay at P1. At P2 they grow with alternating signs, and the trajectory shown settles into a two-cycle (Fig.~\ref{fig:theory}a and b). As $\beta\to\infty$, $\alpha_{\mathrm c}\to0$. Corollary~\ref{cor:g2} describes the effect of G2 on this limiting model.

\begin{corollary}[Limit-cycle amplitude bound under guardrail G2]\label{cor:g2}
Consider the deterministic map in Eq.~(\ref{eq:map}) in the greedy limit, with equal shares at ties. Assume previous allocations remain feasible. Independent acceptance with probability $q\in(0,1]$ replaces $\eta$ by $\vartheta=q\eta$ in the map. Then, for any initial state $x_0\in[0,1]$ whose trajectory does not hit $1/2$ exactly, $x_d$ converges exponentially to the period-2 limit cycle
\[
\Big\{\frac{1}{2-\vartheta},\ \frac{1-\vartheta}{2-\vartheta}\Big\},
\]
and the steady-state day-to-day load fluctuation $|x_d-x_{d-1}|$ converges to $\vartheta/(2-\vartheta)$. Consequently, setting
\[
q\leq\frac{2s}{\eta(1+s)}
\]
ensures that the limiting daily share change in this map does not exceed a target tolerance $s\in(0,1]$.
\end{corollary}
\noindent The proof is given in Supplementary Section S1.2. In this model, without rate limiting ($q=1$, $\eta\approx1$), nearly 100\% of the flexible energy shifts back and forth between slots each day. Setting $q=0.25$ with $\eta=1$ compresses the asymptotic daily fluctuation to $0.25/1.75\approx0.143$ (Fig.~\ref{fig:theory}e), which we adopt as our default design point in Section~\ref{sec:exp}.

In a finite population, the fraction of energy rescheduled each day varies with the random draws and with changes in household tasks that make earlier schedules infeasible.

\subsection{Variance inflation from correlated scheduling decisions}
A shared preference can raise the expected load in a slot even if each home draws its schedule independently. To isolate the additional effect of dependence on variance, consider $M\geq2$ flexible loads able to run in slot $k\in\mathcal K$ of a day, where load $j\in\{1,\dots,M\}$ has rated power $r_j>0$ and binary activation state $\xi_{j,k}\in\{0,1\}$. Let $R=\sum_{j=1}^{M}r_j$ be the total connected flexible capacity, $X_k=\sum_{j=1}^{M}r_j\xi_{j,k}$ be the aggregate flexible load, and $B_k$ be the inflexible background net load. Assume each load activates with marginal probability $q_k=\Pr[\xi_{j,k}=1]\in(0,1)$ and each pair of distinct loads $(j,j')$ exhibits pairwise Pearson correlation $\rho_k=\mathrm{Corr}(\xi_{j,k},\xi_{j',k})\geq0$.

\begin{proposition}[Aggregate load variance and effective sample size]\label{prop:corr}
The aggregate flexible load $X_k$ has expectation $\mathbb E[X_k]=q_kR$ and variance
\[
\mathrm{Var}[X_k]=q_k(1-q_k)\Big[(1-\rho_k)\sum_{j=1}^{M}r_j^2+\rho_kR^2\Big].
\]
Equivalently, the normalized utilization $X_k/R$ has variance $q_k(1-q_k)/\Neff$, where
\[
\Neff=\frac{R^2}{(1-\rho_k)\sum_{j=1}^{M}r_j^2+\rho_kR^2}
\]
is the effective number of statistically independent loads. When all consumption units have equal power ratings ($r_j=r$), this simplifies to $\Neff=M/[1+(M-1)\rho_k]$. Furthermore, the expected total feeder load $B_k+q_kR$ exceeds the real-power limit $C$ if and only if $q_k>(C-B_k)/R$.
\end{proposition}
\noindent The derivation is given in Supplementary Section S1.3. For fixed ratings, $q_k$ determines the expected load. At a given $q_k$, positive $\rho_k$ increases the variance and reduces $\Neff$ (Fig.~\ref{fig:theory}c). The herding index measures the concentration of start times, whereas $\rho_k$ describes dependence between activation indicators in a given slot.

\begin{corollary}[Conditional independence and invariance under G1]\label{cor:g1}
Suppose hard guardrail G1 samples a charging block for each active EV $i$ independently and uniformly from the candidate set $\mathcal S_i(d)$ defined in Eq.~(\ref{eq:set}). Then:
\begin{enumerate}
\item Charging cost. At the given prices, the scheduled EV charging cost for home $i$ exceeds the proposed charging cost by at most $\epsilon E_i(d)$.
\item Conditional independence. Given the candidate sets, the EV activation indicators of different homes are independent, with $\Pr(\xi_{i,k}=1\mid\mathcal S_i(d))=|\{\mathcal B\in\mathcal S_i(d):k\in\mathcal B\}|/|\mathcal S_i(d)|$. For this calculation the power weights are the scheduled charging powers $E_i(d)/(n_i(d)\Delta t)$. When these probabilities share a common value in $(0,1)$, Proposition~\ref{prop:corr} gives $\rho_k=0$ and $\Neff=R^2/\sum_{j=1}^{M}r_j^2$ for the conditional distribution.
\item Backbone invariance. With fixed prices, tasks and charger ratings, if every agent proposes a minimum-cost contiguous block, the distribution of aggregate EV load is independent of the backbone $\theta_i$.
\end{enumerate}
\end{corollary}
\noindent The proof is in Supplementary Section S1.4. Note that the spatial-temporal smoothing achieved by G1 depends on the cardinality $|\mathcal S_i(d)|$ of the near-optimal feasible set. If a home window $\mathcal W^{\mathrm{ev}}_i$ only accommodates a single block, G1 will not change the block.

The bound $\epsilon E_i(d)$ applies to the scheduled EV energy cost at the given prices. Shared candidate sets can still concentrate charging in the same hour. When every proposal is a minimum-cost contiguous block, the candidate sets depend only on local prices, tasks and charger ratings, so G1 removes the effect of the backbone's choice among tied blocks.

\subsection{Congestion game equilibria versus power-limiting envelopes}
Finally, we analyze transformer capacity enforcement by comparing price-based overload penalties with power-limiting envelopes. Consider $N_{\mathrm c}$ homes, each scheduling a single-slot flexible load of rated power $r_i>0$ into a slot $k_i\in\mathcal W_i$. The total feeder load in slot $k$ is $L_k=B_k+\sum_{i:\,k_i=k}r_i$. Under a tariff, a home operating in slot $k$ pays $p_k+s\,\ind(L_k>C)$ per kWh, where $s\geq0$ is a step surcharge triggered whenever aggregate demand exceeds the real-power limit $C$. Alternatively, under a dynamic operating envelope, the net flexible power $z_{i,k}$ of gateway $i$ lies in $[-e^{-}_{i,k},e^{+}_{i,k}]$, with $L_k=B_k+\sum_i z_{i,k}$.

\begin{proposition}[Equilibrium overload avoidance vs.\ power-limiting envelope safety]\label{prop:capacity}
Consider the $N_{\mathrm c}$-player capacity congestion game defined above.
\begin{enumerate}
\item Equilibrium existence: The game admits at least one pure-strategy Nash equilibrium, and every asynchronous best-response (strict unilateral improvement) sequence terminates in finitely many steps. If all homes share a common window $\mathcal W$ and $s=0$, a unique cheapest slot $k^\star$ produces a unique Nash equilibrium in which all $N_{\mathrm c}$ homes herd into $k^\star$.
\item Surcharge overload avoidance: Suppose all homes share $\mathcal W$, base loads satisfy $B_k\leq C$ for all $k\in\mathcal W$, and the surcharge exceeds the maximum intra-window tariff spread, $s>\max_{k,k'\in\mathcal W}(p_k-p_{k'})$. Then every pure-strategy Nash equilibrium is overload-free within the common window ($L_k\leq C$ for all $k\in\mathcal W$) provided that aggregate spare capacity satisfies $\sum_{k\in\mathcal W}\lfloor(C-B_k)/r\rfloor\geq N_{\mathrm c}$ for homogeneous loads ($r_i=r$), or $\sum_{k\in\mathcal W}(C-B_k-\max_{i}r_i)\geq\sum_{i=1}^{N_{\mathrm c}}r_i$ for heterogeneous loads.
\item Power-limiting envelope invariance: If gateway envelopes satisfy $\sum_{i=1}^{N_{\mathrm c}}e^{+}_{i,k}\leq C-B_k$ and $\sum_{i=1}^{N_{\mathrm c}}e^{-}_{i,k}\leq C+B_k$ in every slot $k$, then the aggregate real-power constraint $-C\leq L_k\leq C$ holds for every joint schedule profile (including non-equilibrium transients).
\end{enumerate}
\end{proposition}
\noindent The proof in Supplementary Section S1.5 gives finite convergence via the lexicographic ordering \cite{harks2012weighted}.

Under the stated spare-capacity and price conditions, the surcharge prevents overload at equilibrium (Fig.~\ref{fig:theory}d). Simultaneous updates can still overshoot $C$ during transients. If the two envelope inequalities hold in every slot, hard G3 keeps aggregate real power within $[-C,C]$ for every joint schedule. The simulations evaluate transformer overload separately using the three-phase loading ratio $\varrho_k(d)>1$.

\section{Case studies}\label{sec:exp}

\subsection{Experimental setup}\label{sec:setup}

\begin{figure}[pos=htbp]
\centering
\includegraphics[width=0.5\textwidth]{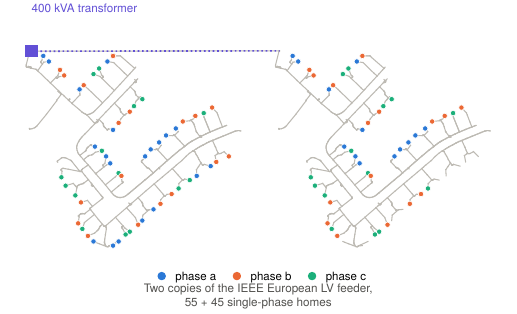}
\caption{IoT testbed. Two circuits connect the $N=100$ homes, colored by phase, to one 400 kVA transformer.}
\label{fig:testbed}
\end{figure}

\textbf{IoT testbed and load data.} Fig.~\ref{fig:testbed} shows the test system with $N=100$ homes. We model two circuits based on the IEEE European Low Voltage Test Feeder \cite{ieeelvfeeder}, with 55 and 45 loads, connected to a common 400 kVA, 11/0.416 kV transformer. Phases a, b, and c supply 35, 36, and 29 homes, respectively. With a power factor of $\cos\varphi_0=0.95$ and a loss margin of $\gamma=0.98$, the real-power capacity of the shared supply is $C=S^{\mathrm{tr}}\cos\varphi_0\,\gamma=372.4$ kW, where $S^{\mathrm{tr}}$ is the transformer rating. We implement the feeder in pandapower \cite{thurner2018} and use its unbalanced three-phase solver to calculate hourly transformer loading and bus voltages. The allowable voltage range is $[V^{\min},V^{\max}]=[0.90,1.10]$ pu.

The fixed loads, heating and cooling demand, and hot-water draws come from the 100 homes in the CityLearn neighborhood in Travis County, Texas \cite{nweye2025}. These profiles are based on the calibrated NREL End-Use Load Profiles \cite{wilson2022}. We convert thermal demand to electrical demand using a coefficient of performance of 3.0. The main case covers 1--14 October 2018. Each scheduling period begins at noon ($k_0=12$ h) and includes $K=24$ hourly slots ($\Delta t=1$ h), ending with the 11:00 slot on the following day.

\textbf{Homes and DER.} We use fixed random seeds to generate home characteristics and daily tasks. The occupancy categories are commuter homes (55\%), i.e., homes whose residents work away from home during the daytime, homes with someone at home most of the day (35\%), and night-shift workers (10\%). Occupancy determines the feasible operating windows. Forty percent of the homes own an EV with a 7.2 kW charger (70\%) or a 3.6 kW charger (30\%). The daily EV energy requirement is 6 to 18 kWh for commuters and night-shift workers and 3 to 10 kWh on 60\% of the days for the other homes. Dishwasher cycles (0.7 kW for 2 h) occur on 70\% of the days and laundry cycles (1.5 kW for 2 h) on 40\%.

In the DER setting, 30\% of the homes have a 7.4 kW PV system \cite{barbose2024tts} with a battery of $\bar S_i=13.5$ kWh and 5 kW \cite{teslapowerwall} and an efficiency of $\sigma=\sqrt{0.9}$. We assign electric water heaters to 54\% of homes, following the Texas share \cite{eia2023recs}. We model residential water heating as a flexible load \cite{chassin2008gridlabd} and set the heater rating to 4.5 kW and storage to $\bar Q_i=8.8$ kWh. The PV output follows the PVWatts model in pvlib \cite{dobos2014pvwatts,holmgren2018pvlib} with the weather of the CityLearn files. Exports earn $p^{\mathrm{ex}}=0.04$ USD/kWh. The baseline export limit is 5 kW per home. The thermostat offset uses $g=2$ $^\circ$C and $\chi=0.08$, i.e., 8\% of the heating and cooling load per degree.

\textbf{IoT agents and reference controllers.} The IoT agents use Claude Haiku 5.5 or Claude Sonnet 5.5 as the backbone, and the data object of Section~\ref{sec:agent} is a JSON object. Table~\ref{tab:backbones} summarizes the measurements underlying the parameters $\Theta_\theta$ of Section~\ref{sec:mapping}. To estimate the tie-breaking distribution $\boldsymbol\varpi_\theta$, we collect 200 responses per model across two occupancy patterns and five user attitudes. To assess price sensitivity and estimate schedule retention, we present two charging blocks and identify the previous day's choice. The price difference ranges from $-0.04$ to $0.04$ USD/kWh. This test yields 360 responses per model. Supplementary Section S2 gives both probe prompts. Both backbones selected the lower-price block in almost all responses (Table~\ref{tab:backbones}), so we use the limiting case $\beta\to\infty$ in the two-slot analysis of Section~\ref{sec:theory}.

We compare the IoT agents with five numerical controllers using the same home data and random seeds. The earliest-start controller starts each task at the earliest feasible time. The lowest-price rule selects the cheapest feasible hours and resolves ties, i.e., hours with the same price, by choosing the earliest hour. The random controller samples uniformly from feasible hours. The matched controller selects a minimum-cost contiguous EV charging block, resolves ties according to $\boldsymbol\varpi_\theta$, and retains the previous block with probability $\nu_\theta$. We set $\nu_\theta=0$ for Haiku to approximate the measured value of 0.08 and $\nu_\theta=0.6$ for Sonnet. Finally, the centralized scheduler solves a mixed-integer program to minimize the daily peak across all homes.

We also compare the IoT agents with four traditional demand response methods without an LLM. The randomized-delay controller follows the lowest-price rule and delays the EV charging block by 0 to 2 h at random. This hourly baseline is inspired by the British smart charge point regulations, which specify a default maximum delay of 10 min and require support for delays up to 30 min \cite{uk2021smartcharge}. The valley-filling method follows the decentralized EV charging algorithm in \cite{gan2013}, where the aggregator broadcasts a signal proportional to the aggregate demand and the EVs update their charging profiles until convergence. The game-theoretic scheduler adapts \cite{mohsenianrad2010}. In our implementation, each home in turn minimizes the shared supply cost $p_k(d)L_k(d)+c^{\mathrm q}L_k(d)^2$ with $c^{\mathrm q}=\bar p/C$ until a Nash equilibrium is reached. These two methods allow a variable EV charging power and also schedule the water heaters in the DER scenarios. The independent RL controller of each home uses tabular Q-learning \cite{vazquezcanteli2019review} to select the EV charging block and is trained on 28 days of September 2018. The other loads follow the lowest-price rule.

\begin{table}[pos=htbp]
\centering
\caption{Measured scheduling behavior of the IoT agents built on the two LLM backbones. The replanning rate is the fraction of EV home-days on which the charging start time differs from the previous day's start time under RTP.}
\label{tab:backbones}
\small
\renewcommand{\arraystretch}{1.12}
\begin{tabularx}{\textwidth}{|>{\raggedright\arraybackslash}X|>{\centering\arraybackslash}p{0.27\textwidth}|>{\centering\arraybackslash}p{0.27\textwidth}|}
\hline
Parameter & Claude Haiku 5.5 & Claude Sonnet 5.5 \\ \hline
Two most frequent starts (share of replies) & 23 h: 60\%; 03 h: 39\% & 23 h: 79\%; 03 h: 18\% \\ \hline
Lower-price block selected (unequal prices) & 319 of 320 replies & 320 of 320 replies \\ \hline
Retention probability $\nu_\theta$ at equal prices & 0.08 & 0.60 \\ \hline
Replanning rate $\eta_\theta$ under RTP & 0.97 & 0.98 \\ \hline
Invalid first replies & 3.8\% (3.1\% with DER) & 0.3\% \\ \hline
\end{tabularx}
\end{table}

\textbf{Scenarios.} Table~\ref{tab:scen} summarizes the cases. We test guardrail G1 under TOU pricing, guardrail G2 under RTP, and guardrail G3 with DER. The main Haiku experiments use five random seeds. For Sonnet, we use three seeds to evaluate the baselines and the hard guardrails G1 and G2.

\begin{table}[pos=htbp]
\centering
\caption{Scenario definitions. All scenarios last 14 days with two burn-in days.}
\label{tab:scen}
\small
\renewcommand{\arraystretch}{1.12}
\begin{tabularx}{\textwidth}{|>{\raggedright\arraybackslash}p{0.17\textwidth}|>{\raggedright\arraybackslash}p{0.22\textwidth}|>{\centering\arraybackslash}p{0.06\textwidth}|>{\raggedright\arraybackslash}X|}
\hline
Scenario & Aggregator signal & DER & Guardrails and variants \\ \hline
TOU & Signal S1, TOU prices & & None; G1 soft; G1 hard (Haiku and Sonnet) \\ \hline
RTP & Signal S1, RTP with $\alpha=0.10$ & & None; G2 soft; G2 hard (Haiku and Sonnet) \\ \hline
DER-TOU & Signal S4, TOU prices & \checkmark & None; water heaters only; G1 hard; G3 soft; G3 hard \\ \hline
DER-RTP & Signal S4, RTP & \checkmark & None; G2 hard; G3 hard \\ \hline
Capacity & Signal S2, 250 kVA & & No message; transformer information; capacity charge; aggregator cap \\ \hline
Curtailment & Signal S2, 400 kVA & & Request of 40\% from 17 h to 20 h \\ \hline
Peer reports & Signal S3, TOU prices & & Descriptive report; report with approval \\ \hline
Generality & Signal S1, July and Alameda County & & None, under TOU prices and RTP (3 seeds) \\ \hline
\end{tabularx}
\end{table}

\textbf{Signals and prices.} The TOU tariff uses $p^{\mathrm{off}}=0.10$ USD/kWh from 23 h to 07 h, $p^{\mathrm{pk}}=0.30$ USD/kWh from 16 h to 21 h, and $p^{\mathrm{sh}}=0.15$ USD/kWh otherwise. The RTP rule of Eq.~(\ref{eq:rtp}) uses $\bar p=0.15$ USD/kWh, $\alpha=0.10$ USD/kWh, and $p^{\mathrm{fl}}=0.01$ USD/kWh. On the first day, the load of the earliest-start schedules replaces the load of the previous day.

We set $\nu^{\mathrm{peer}}=20\%$ in the peer reports. One variant adds an evaluative message \cite{schultz2007}. The envelope uses $\xi=0.95$ and $V^{\mathrm{ex}}=1.09$ pu. We set $e^{-}_{\min}=1.5$ kW and $e^{-}_{\max}=10$ kW for each single-phase home, based on the per-phase range offered in parts of the SA Power Networks service area \cite{sapnflex}. Each response of the backbone includes an explanation of at most $w^{\max}=15$ words. The capacity scenario uses a 250 kVA transformer and $s=0.50$ USD/kWh. The curtailment request indicates a 40\% reduction from 17 h to 20 h, and each home receives a credit of 2 USD if the neighborhood meets the target. Guardrail G1 uses $\epsilon=0.005$ USD/kWh, and guardrail G2 uses $q=0.25$, which Corollary~\ref{cor:g2} links to a limiting share change of 0.143 in the two-slot model for $\eta=1$.

\textbf{Implementation and statistical analysis.} We implement the testbed in Python. For each scenario, a given random seed generates the same homes, tasks, weather conditions, and DER configuration for all controllers. We exclude the first two days of each 14-day run from the summary statistics and average the results across seeds. For paired comparisons, we compute differences within each seed and obtain 95\% percentile bootstrap intervals from 4,000 resamples of these paired differences. Intervals for individual conditions use resampled seed means. In the Python implementation, hard guardrails G1 and G2 required approximately 14 and 3~$\mu$s per schedule, respectively.

\subsection{Overall performance}\label{sec:overall}

\begin{figure}[pos=htbp]
\centering
\includegraphics[width=\textwidth]{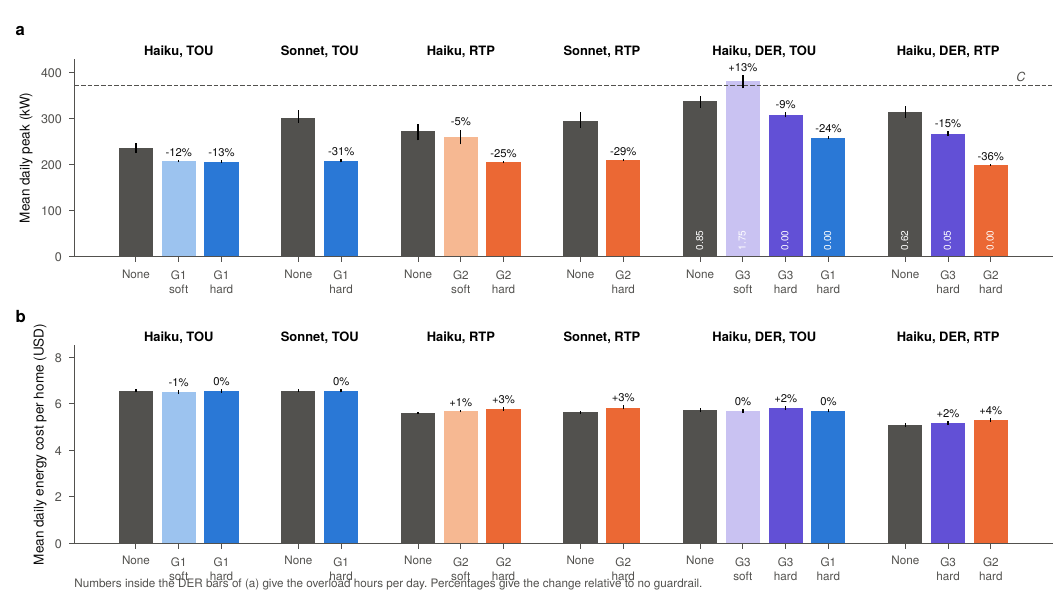}
\caption{Overall performance of the guardrails. (a) Mean daily peak and (b) mean daily energy cost per home for each scenario without a guardrail and with the soft and hard guardrails. Numbers inside the DER bars in (a) give mean overload hours per day. Error bars show 95\% bootstrap intervals over seeds, and the dashed line marks the real-power capacity $C$ of the shared supply.}
\label{fig:overall}
\end{figure}

Fig.~\ref{fig:overall}a shows that the hard guardrails lowered the mean daily peak in every scenario, with the largest reductions under RTP with DER, where the IoT agents had the most flexible energy. In the DER scenarios, hard guardrail G1 under TOU pricing and hard guardrail G2 under RTP removed all overload hours (Fig.~\ref{fig:der}e and Table~\ref{tab:der}). The cost of reducing peak demand depends on how the gateway changes the schedule (Fig.~\ref{fig:overall}b). Guardrail G1 selected charging blocks of similar cost and changed the reported mean daily energy cost by at most one cent per home. Guardrail G2 occasionally retained a schedule after prices changed and increased the mean energy cost by a few percent. Prompt instructions produced less consistent results. Soft guardrail G1 lowered the peak but left EV starts more concentrated than hard G1 (Table~\ref{tab:guard}). Soft guardrail G2 lowered the peak much less than its hard form. Under TOU pricing with DER, the peak and overload duration were higher with soft G3 than without a guardrail (Fig.~\ref{fig:overall}a and Fig.~\ref{fig:der}e).

\subsection{Diversity guardrail}\label{sec:g1}

\begin{figure}[pos=htbp]
\centering
\includegraphics[width=\textwidth]{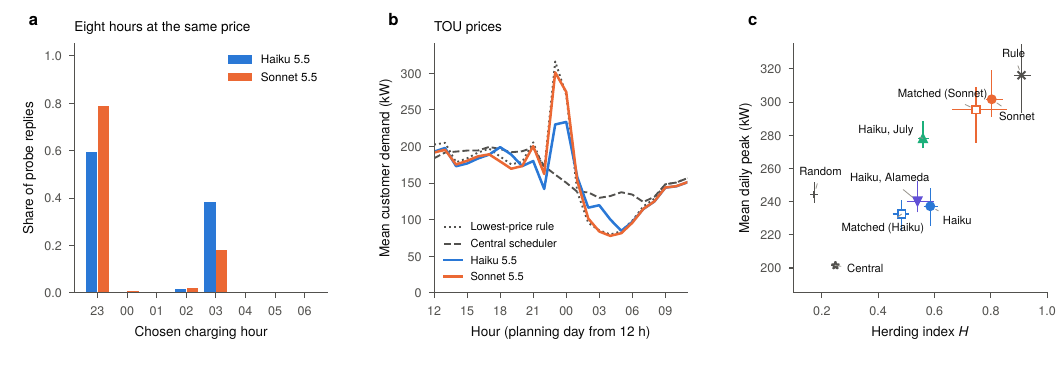}
\caption{IoT agents under TOU prices without guardrails. (a) Hour chosen by each backbone among eight night hours of equal price (200 probe replies per backbone). (b) Mean hourly demand. (c) Herding index and mean daily peak with 95\% bootstrap intervals over seeds, including the Haiku runs for July and for Alameda County (Section~\ref{sec:general}).}
\label{fig:s1}
\end{figure}

Without guardrails, the IoT agents inherited the tie-breaking preference of their backbone. Fig.~\ref{fig:s1}a shows that both backbones favored 23:00 among hours of equal price, and Sonnet did so more strongly than Haiku. Under TOU pricing, this preference produced a sharp demand peak at the start of the off-peak period (Fig.~\ref{fig:s1}b). The backbone with the stronger preference for one hour reached both a higher herding index and a higher peak (Fig.~\ref{fig:s1}c). Both backbones produced peaks between those of the centralized scheduler and the lowest-price rule (Fig.~\ref{fig:s1}c).

\begin{figure}[pos=htbp]
\centering
\includegraphics[width=\textwidth]{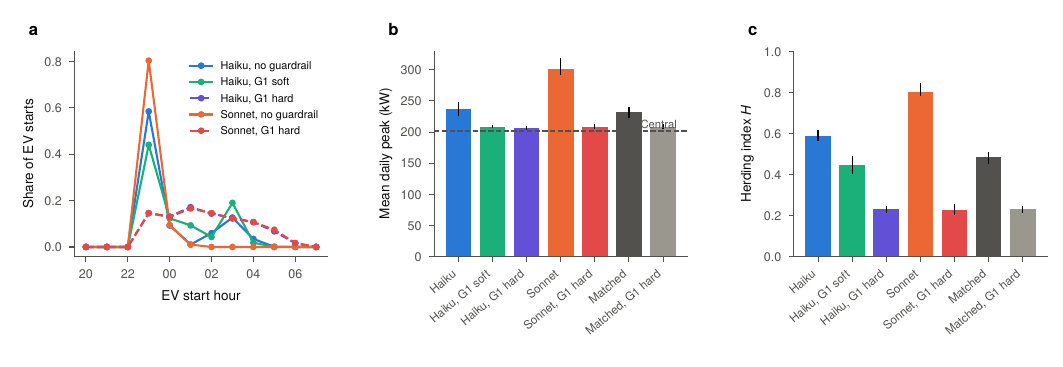}
\caption{Guardrail G1 under TOU prices. (a) Distribution of the EV start hours. (b) Mean daily peak and (c) herding index with 95\% bootstrap intervals over seeds. The dashed line in (b) marks the centralized scheduler.}
\label{fig:g1}
\end{figure}

\begin{table}[pos=htbp]
\centering
\caption{Effect of the guardrails on the mean daily peak, the EV herding index, the lag-1 load statistic, and the mean daily energy cost per home. Differences are paired by seed with 95\% bootstrap intervals.}
\label{tab:guard}
\small
\renewcommand{\arraystretch}{1.12}
\begin{tabularx}{\textwidth}{|>{\raggedright\arraybackslash}p{0.23\textwidth}|>{\centering\arraybackslash}p{0.07\textwidth}|>{\centering\arraybackslash}X|>{\centering\arraybackslash}p{0.07\textwidth}|>{\centering\arraybackslash}p{0.06\textwidth}|>{\centering\arraybackslash}X|}
\hline
Condition & Peak (kW) & Peak change (kW) & Herding index & Lag-1 & Energy cost change (USD/day) \\ \hline
Haiku, TOU & 237 & -- & 0.59 & 0.38 & -- \\ \hline
Haiku, TOU, G1 soft & 209 & $-28.7$ [$-36.9$, $-19.9$] & 0.44 & 0.35 & $-0.05$ [$-0.05$, $-0.04$] \\ \hline
Haiku, TOU, G1 hard & 206 & $-30.8$ [$-38.1$, $-21.6$] & 0.23 & 0.35 & $-0.01$ [$-0.01$, $0.00$] \\ \hline
Sonnet, TOU & 302 & -- & 0.80 & 0.41 & -- \\ \hline
Sonnet, TOU, G1 hard & 209 & $-92.8$ [$-106.2$, $-82.8$] & 0.22 & 0.37 & $0.00$ [$-0.01$, $0.00$] \\ \hline
Haiku, RTP & 273 & -- & 0.51 & $-0.59$ & -- \\ \hline
Haiku, RTP, G2 soft & 260 & $-12.5$ [$-18.6$, $-6.7$] & 0.53 & $-0.52$ & $0.07$ [$0.07$, $0.08$] \\ \hline
Haiku, RTP, G2 hard & 206 & $-67.1$ [$-80.8$, $-49.9$] & 0.25 & 0.16 & $0.17$ [$0.14$, $0.19$] \\ \hline
Sonnet, RTP & 295 & -- & 0.60 & $-0.64$ & -- \\ \hline
Sonnet, RTP, G2 hard & 210 & $-85.7$ [$-102.5$, $-71.1$] & 0.24 & 0.10 & $0.20$ [$0.17$, $0.23$] \\ \hline
\end{tabularx}
\end{table}

Hard guardrail G1 spread the EV start times across the off-peak period (Fig.~\ref{fig:g1}a). It lowered the herding index of both backbones to a similar low value and reduced the mean daily peak without increasing the mean energy cost (Fig.~\ref{fig:g1}b and c, Table~\ref{tab:guard}). The reduction was larger for Sonnet, whose IoT agents herded more strongly without the guardrail. With hard guardrail G1, the two backbones and the matched controller reached almost the same peak, close to that of the centralized scheduler (Fig.~\ref{fig:g1}b). This finding agrees with Corollary~\ref{cor:g1}, which states that for fixed prices, tasks and charger ratings the EV load distribution under G1 is independent of the backbone when all agents propose minimum-cost contiguous blocks.

Soft guardrail G1 reduced the peak by a similar amount as its hard form, but it left a much higher herding index (Fig.~\ref{fig:g1}c, Table~\ref{tab:guard}). Fig.~\ref{fig:g1}a explains this difference. The prompt instruction moved part of the starts from 23:00 to 03:00, so the starts remained concentrated in two hours instead of being spread over the off-peak period.

\subsection{Replanning-rate guardrail}\label{sec:g2}

\begin{figure}[pos=htbp]
\centering
\includegraphics[width=\textwidth]{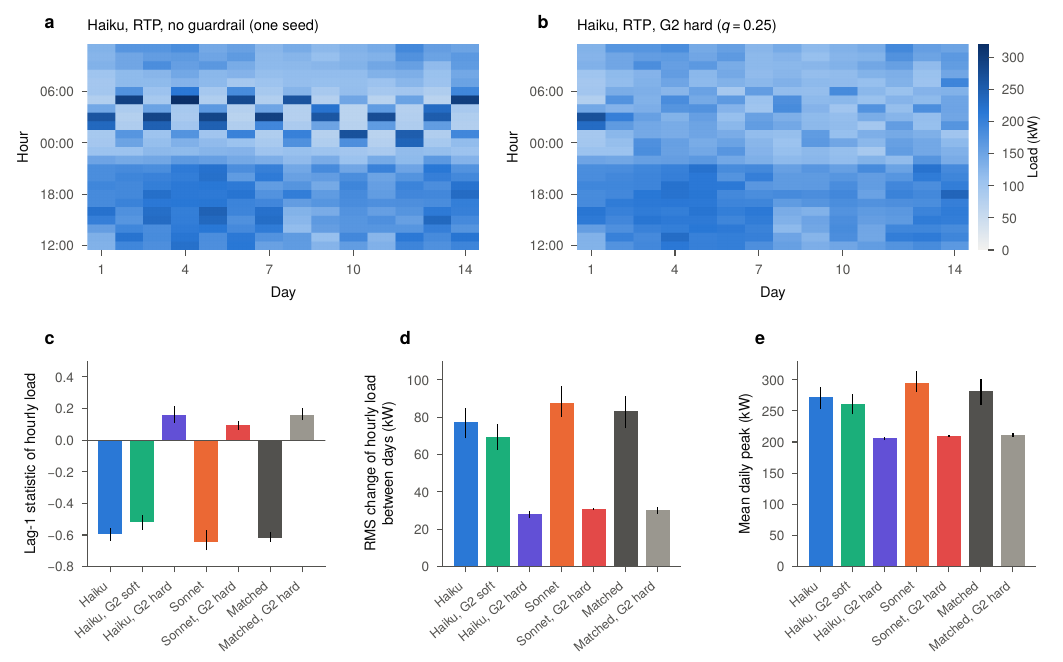}
\caption{Guardrail G2 under RTP. The heat maps show hourly aggregate load over 14 days for Haiku (a) without a guardrail and (b) with hard G2 ($q=0.25$). Each heat map shows one simulation run. Panels (c), (d) and (e) compare the lag-1 load statistic, the root-mean-square change in hourly load between consecutive days and the mean daily peak, respectively. Bars show means across seeds and error bars show 95\% bootstrap intervals.}
\label{fig:g2}
\end{figure}

Without guardrails under RTP, the peak hour of the IoT agents changed from one day to the next, and the demand in a given nighttime hour alternated between high and low values (Fig.~\ref{fig:g2}a). Both backbones revised their charging start times on nearly every day (Table~\ref{tab:backbones}) and had a strongly negative lag-1 statistic (Fig.~\ref{fig:g2}c). At the tested slope $\alpha=0.10$, the alternation is consistent with the greedy limit of the two-slot model (Proposition~\ref{prop:stability}).

Hard guardrail G2 removed the alternating pattern (Fig.~\ref{fig:g2}b). The lag-1 statistic changed from negative to positive for both backbones and the matched controller (Fig.~\ref{fig:g2}c). In all three cases, hard G2 reduced the root-mean-square change between consecutive daily load profiles (Fig.~\ref{fig:g2}d) and lowered the mean daily peak (Fig.~\ref{fig:g2}e). Mean household energy costs rose slightly for both backbones (Table~\ref{tab:guard}). Soft guardrail G2 left the lag-1 statistic negative and reduced the peak much less (Fig.~\ref{fig:g2}c and e).

\subsection{Distributed energy resources and operating envelopes}\label{sec:der}

\begin{figure}[pos=htbp]
\centering
\includegraphics[width=\textwidth]{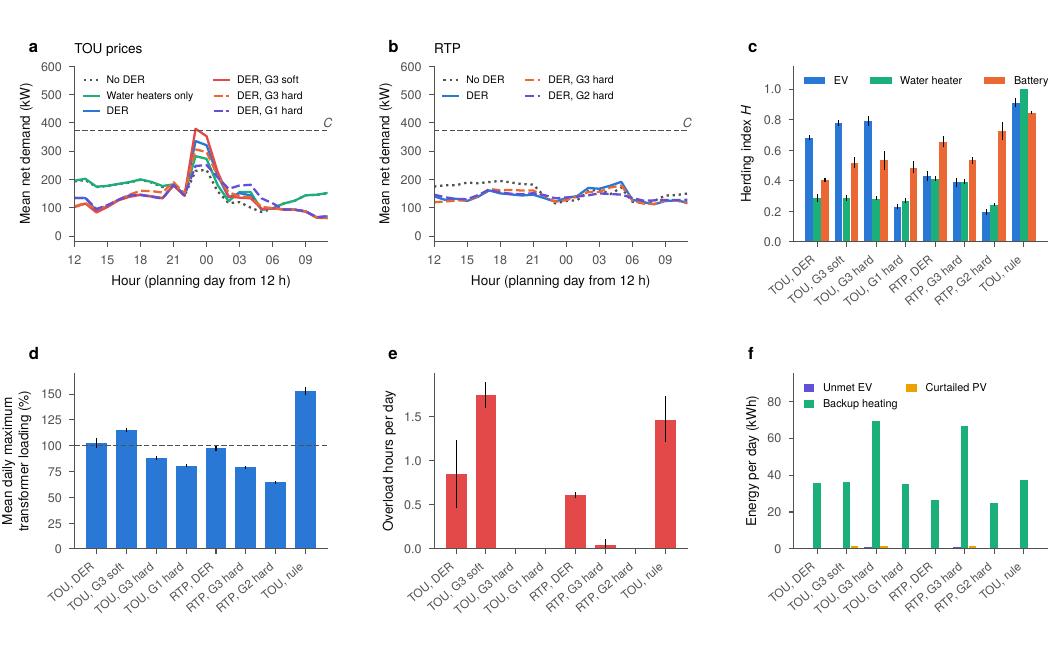}
\caption{IoT agents with the Haiku backbone in homes with rooftop PV, batteries, and water heaters (signal S4). (a), (b) Mean hourly net demand under TOU prices and RTP. The dashed line marks the real-power capacity $C$ of the shared supply. (c) Herding index of the EVs, water heaters, and batteries. (d) Mean daily maximum transformer loading, (e) overload hours per day, and (f) undelivered EV energy, backup heating, and curtailed PV energy. The last condition is the lowest-price rule with DER under TOU prices.}
\label{fig:der}
\end{figure}

\begin{table}[pos=htbp]
\centering
\caption{IoT agents with the Haiku backbone and DER. Max. loading is the mean daily maximum transformer loading across the simulated days, expressed as a percentage of the rating. Unmet EV denotes EV energy that could not be delivered within the plug-in window, and backup denotes the energy of the backup heaters of the water tanks.}
\label{tab:der}
\small
\renewcommand{\arraystretch}{1.12}\setlength{\tabcolsep}{4pt}
\begin{tabularx}{\textwidth}{|>{\raggedright\arraybackslash}X|>{\centering\arraybackslash}p{0.07\textwidth}|>{\centering\arraybackslash}p{0.08\textwidth}|>{\centering\arraybackslash}p{0.09\textwidth}|>{\centering\arraybackslash}p{0.09\textwidth}|>{\centering\arraybackslash}p{0.09\textwidth}|>{\centering\arraybackslash}p{0.10\textwidth}|}
\hline
Condition & Peak (kW) & Max. loading (\%) & Overload (h/day) & Unmet EV (kWh/day) & Backup (kWh/day) & Energy cost (USD/day) \\ \hline
TOU, no guardrail & 339 & 103 & 0.85 & 0.0 & 35.8 & 5.72 \\ \hline
TOU, G3 soft (stated envelope) & 382 & 116 & 1.75 & 0.0 & 36.3 & 5.69 \\ \hline
TOU, G3 hard (enforced envelope) & 308 & 88 & 0.00 & 0.9 & 69.4 & 5.82 \\ \hline
TOU, G1 hard & 259 & 80 & 0.00 & 0.0 & 35.4 & 5.71 \\ \hline
TOU, lowest-price rule & 498 & 153 & 1.47 & 0.0 & 37.3 & 6.02 \\ \hline
RTP, no guardrail & 314 & 98 & 0.62 & 0.0 & 26.3 & 5.08 \\ \hline
RTP, G3 hard (enforced envelope) & 268 & 79 & 0.05 & 0.9 & 66.7 & 5.17 \\ \hline
RTP, G2 hard & 200 & 65 & 0.00 & 0.0 & 24.6 & 5.29 \\ \hline
\end{tabularx}
\end{table}

DER strengthened the collective behavior of the IoT agents. Under TOU pricing, water heaters and batteries added flexible load to the same off-peak hours as the EVs. This raised the peak (Fig.~\ref{fig:der}a) and pushed the mean daily maximum transformer loading above the rating (Fig.~\ref{fig:der}d). Under RTP, the demand still oscillated between days (Fig.~\ref{fig:der}b). The lowest-price rule, which places all flexible loads in the cheapest hours, overloaded the transformer far more than the IoT agents did (Fig.~\ref{fig:der}d).

Fig.~\ref{fig:der}e and f show the trade-off of the enforced envelope. Hard G3 reduced mean transformer overload duration from 0.85 to 0.00 h/day under TOU pricing and from 0.62 to 0.05 h/day under RTP. Under both tariffs its power limits left some EV energy undelivered and increased backup water heating (Fig.~\ref{fig:der}f, Table~\ref{tab:der}). In contrast, hard guardrail G1 under TOU pricing and hard guardrail G2 under RTP removed the overloads while delivering the full EV energy (Fig.~\ref{fig:der}e and f). They also achieved lower peaks than the enforced envelope (Table~\ref{tab:der}).

Under TOU pricing, the mean daily peak was 382 kW with the soft G3 prompt and 339 kW without a guardrail. The corresponding mean overload durations were 1.75 and 0.85 h/day (Fig.~\ref{fig:der}e and Table~\ref{tab:der}). The herding indices for EVs and batteries were also higher with soft G3 (Fig.~\ref{fig:der}c).

\subsection{Capacity messages, curtailment requests, and peer reports}\label{sec:msgs}

\begin{table}[pos=htbp]
\centering
\caption{Aggregator messages for IoT agents with the Haiku backbone. The capacity settings use a 250 kVA transformer. Differences are paired by seed. Brackets give 95\% bootstrap intervals where reported.}
\label{tab:msgs}
\small
\renewcommand{\arraystretch}{1.12}
\begin{tabularx}{\textwidth}{|>{\raggedright\arraybackslash}p{0.27\textwidth}|>{\centering\arraybackslash}X|>{\centering\arraybackslash}X|>{\centering\arraybackslash}p{0.07\textwidth}|>{\centering\arraybackslash}X|}
\hline
Condition & Overload change (h/day) & Peak change (kW) & Lag-1 & Energy cost change (USD/day) \\ \hline
250 kVA, no message & -- (3.48 h/day) & -- & 0.40 & -- \\ \hline
Transformer information & $-0.75$ [$-0.97$, $-0.53$] & $-8.9$ [$-11.6$, $-6.2$] & $-0.02$ & $-0.06$ [$-0.07$, $-0.06$] \\ \hline
Capacity charge & $-0.62$ [$-1.02$, $-0.22$] & $-0.9$ [$-4.3$, $2.6$] & $-0.29$ & $3.21$ [$2.54$, $4.04$] \\ \hline
Aggregator cap & $-0.77$ [$-1.02$, $-0.52$] & $-13.5$ [$-21.7$, $-4.4$] & $-0.21$ & $-0.07$ [$-0.09$, $-0.06$] \\ \hline
Curtailment request (400 kVA) & 0.00 & $37.9$ [$31.7$, $44.1$] & 0.40 & $-0.05$ \\ \hline
Peer reports, descriptive & 0.00 & $4.2$ [$0.0$, $8.3$] & 0.38 & $-0.05$ \\ \hline
Peer reports with approval & 0.00 & $7.3$ [$3.5$, $11.1$] & 0.38 & $-0.07$ \\ \hline
\end{tabularx}
\end{table}

Table~\ref{tab:msgs} shows that all three capacity strategies reduced the overload hours of the 250 kVA transformer by a similar amount, but at different costs to the homes. Reporting the rating and the previous day's peak achieved this reduction without increasing the energy cost. The capacity charge achieved it at a much higher energy cost, and the aggregator cap left part of the EV energy undelivered (15.6 kWh per day, not shown in the table). With all three strategies, the lag-1 statistic became close to zero or negative (Table~\ref{tab:msgs}). The IoT agents tended to avoid the hours that were heavily loaded on the previous day, a response similar to the price feedback in Proposition~\ref{prop:stability}.

The curtailment request reduced the demand between 17:00 and 20:00 by 33\%, only slightly more than the 30\% achieved by TOU pricing alone, and the neighborhood never met the target. Since the IoT agents shifted the evening loads to the start of the off-peak period, the request increased the nighttime peak (Table~\ref{tab:msgs}). Peer reports had only a small effect on the peak (Table~\ref{tab:msgs}).

\subsection{Accuracy of numerical controllers}\label{sec:surr}

\begin{figure}[pos=htbp]
\centering
\includegraphics[width=0.62\textwidth]{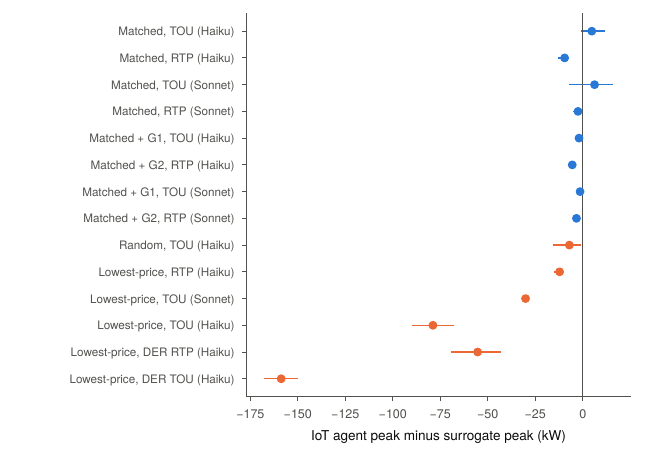}
\caption{Difference between the mean daily peak of the IoT agents and that of a numerical surrogate on the same homes and seeds. Blue markers denote matched controllers, and orange markers denote uncalibrated rules. Error bars show 95\% bootstrap intervals of the paired differences.}
\label{fig:surr}
\end{figure}

An aggregator can use a numerical controller to estimate the aggregate demand before introducing a new signal. Fig.~\ref{fig:surr} shows that the matched controllers, which were calibrated only with the responses to the scheduling tests, predicted the peak of the IoT agents closely under both TOU pricing and RTP, with and without guardrails. In contrast, the lowest-price rule overestimated the peak, especially with DER (Fig.~\ref{fig:surr}), and the random controller underestimated the herding index (Fig.~\ref{fig:s1}c). These comparisons show how the choice of a tie-breaking rule affects the estimated peak and concentration of start times. Guardrails G1 and G2 also reduced the peaks of the numerical controllers. For the lowest-price rule with DER, guardrail G1 reduced the TOU peak by 134 kW and guardrail G2 reduced the RTP peak by 136 kW (not shown in the figures). This suggests that the guardrails can also reduce peaks for numerical schedulers with common tie-breaking rules.

\subsection{Comparison with traditional demand response methods}\label{sec:trad}

\begin{table}[pos=htbp]
\centering
\caption{Comparison with traditional demand response methods. Peak is the mean daily peak (kW), cost is the mean daily energy cost per home (USD), lag-1 is the lag-1 statistic of the hourly demand, and overload is the mean number of overloaded hours per day. The IoT agents use the Haiku backbone, and the hard guardrail is G1 under TOU pricing and G2 under RTP. The centralized scheduler does not model DER.}
\label{tab:trad}
\small
\renewcommand{\arraystretch}{1.0}
\setlength{\tabcolsep}{4pt}
\begin{tabularx}{\textwidth}{|>{\raggedright\arraybackslash}X|>{\centering\arraybackslash}p{0.05\textwidth}|>{\centering\arraybackslash}p{0.05\textwidth}|>{\centering\arraybackslash}p{0.05\textwidth}|>{\centering\arraybackslash}p{0.05\textwidth}|>{\centering\arraybackslash}p{0.05\textwidth}|>{\centering\arraybackslash}p{0.05\textwidth}|>{\centering\arraybackslash}p{0.075\textwidth}|>{\centering\arraybackslash}p{0.05\textwidth}|>{\centering\arraybackslash}p{0.075\textwidth}|}
\hline
Controller & \multicolumn{2}{c|}{TOU} & \multicolumn{3}{c|}{RTP} & \multicolumn{2}{c|}{DER-TOU} & \multicolumn{2}{c|}{DER-RTP} \\ \cline{2-10}
 & Peak & Cost & Peak & Lag-1 & Cost & Peak & Overload & Peak & Overload \\ \hline
IoT agents, no guardrail & 237 & 6.55 & 273 & $-$0.59 & 5.60 & 339 & 0.85 & 314 & 0.62 \\ \hline
IoT agents, hard guardrail & 206 & 6.55 & 206 & 0.16 & 5.77 & 259 & 0.00 & 200 & 0.00 \\ \hline
Lowest-price rule & 316 & 6.72 & 285 & $-$0.62 & 5.81 & 498 & 1.47 & 370 & 0.92 \\ \hline
Centralized scheduler & 202 & 6.82 & 202 & $-$0.03 & 6.00 & -- & -- & -- & -- \\ \hline
Randomized delay & 239 & 6.73 & 247 & $-$0.30 & 5.91 & 392 & 1.12 & 322 & 0.60 \\ \hline
Valley filling \cite{gan2013} & 210 & 6.77 & 221 & 0.23 & 5.99 & 211 & 0.00 & 242 & 0.00 \\ \hline
Game-theoretic \cite{mohsenianrad2010} & 210 & 6.72 & 206 & 0.48 & 5.99 & 213 & 0.00 & 220 & 0.00 \\ \hline
Independent RL & 231 & 6.83 & 234 & 0.00 & 6.04 & 372 & 0.93 & 277 & 0.23 \\ \hline
\end{tabularx}
\end{table}

Table~\ref{tab:trad} highlights three points. First, without DER, the hard guardrails reached peaks similar to those of the valley-filling and game-theoretic methods, which also removed the oscillation under RTP. However, these methods needed about 50 message rounds or 4 to 7 passes over all homes per day, whereas the hard guardrails use only the signals that the gateway already receives. Second, randomized delay and independent RL both yielded higher mean daily peaks than the corresponding hard guardrail in all four settings. Note that our RL controller is a tabular learner with a short training budget. Third, with DER, the valley-filling and game-theoretic methods had lower TOU peaks than hard guardrail G1 because they also scheduled the water heaters, while hard guardrail G2 had the lowest peak under RTP. Relative to the lowest-price rule, which uses the same thermostat setting, the traditional methods changed the energy cost by less than 2\% under TOU pricing and increased it by up to about 4\% under RTP.

\subsection{Effects of season and climate}\label{sec:general}
We repeated the Haiku baseline simulations for signal S1 (electricity prices) using three seeds in each of two additional settings. The first used July data from Travis County, when cooling accounts for most of the load. The second used the CityLearn neighborhood in Alameda County, which has a milder climate. Under TOU pricing, both settings had a herding index similar to that of the main October case, and the July case had a higher peak because cooling raised the base load (Fig.~\ref{fig:s1}c). Under RTP, the peak hour changed every day, and the lag-1 statistics remained between $-0.61$ and $-0.56$. Both herding and oscillation occurred in all three baseline settings.

\section{Conclusions}\label{sec:concl}
This paper proposed guardrails for LLM-based IoT agents in demand side management. Shared preferences among equally priced hours concentrated EV starts under TOU pricing. Under RTP, frequent switches to cheaper hours led to alternating demand. Two major findings emerge. First, the hard diversity guardrail G1 reduced the mean daily peak by 13\% to 31\% without increasing the mean household energy cost at the reported precision and made the peak nearly independent of the backbone, whereas the same instruction given only in the prompt was less effective. Second, the hard replanning-rate guardrail G2 removed the day-to-day oscillation under RTP at a 3\% to 4\% increase in mean household energy cost. In the DER runs, G1 under TOU pricing and G2 under RTP eliminated all overloads while delivering the full EV energy. Without DER, the hard guardrails also reached peaks similar to those of game-theoretic and valley-filling scheduling without their iterative message exchange. In our Python implementation, G1 and G2 each took microseconds per schedule and required no additional coordination rounds. Future work can evaluate the sensitivity to the guardrail parameters and extend G1 to batteries and water heaters, and test additional backbones and field deployments.

\section*{CRediT authorship contribution statement}
\textbf{Hanwen Zhang:} Conceptualization, Methodology, Formal analysis. \textbf{Dusit Niyato:} Methodology, Writing -- review and editing. \textbf{Yinqiu Liu:} Validation, Writing -- review and editing. \textbf{Wei Zhang:} Writing -- review and editing.

\section*{Declaration of competing interest}
The authors declare that they have no known competing financial interests or personal relationships that could have appeared to influence the work reported in this paper.

\section*{Data availability}
The CityLearn home profiles and weather data are based on the NREL End-Use Load Profiles \cite{nweye2025,wilson2022}. Supplementary Section~S2 provides the prompts used for household scheduling and the decision probes.

\section*{Declaration of generative AI and AI-assisted technologies in the manuscript preparation process}
During the preparation of this work, the authors used Claude (Anthropic) to write and test the simulation code and to draft and edit the manuscript. They also used ChatGPT (OpenAI) to revise the language and improve clarity. The authors take full responsibility for the content of the article. Section~\ref{sec:exp} describes the LLM-based IoT agents evaluated in the experiments.

\end{document}


\begin{center}
{\Large Supplementary material for}\\[4pt]
{\large Guardrails against herding and oscillation of large language model home energy agents in IoT demand response}\\[6pt]
Hanwen Zhang, Dusit Niyato, Yinqiu Liu, and Wei Zhang
\end{center}
All equation, proposition, corollary, and section numbers without the prefix S refer to the main paper.
\section*{S1\quad Proofs}

\subsection*{S1.1\quad Proof of Proposition 1 (RTP closed-loop stability condition)}
The proof combines Jacobian linearization of one-dimensional discrete-time dynamical systems [S1], discrete-choice logit response modeling [S2], and a third-order Taylor expansion at the nonhyperbolic flip-bifurcation boundary $f'(x^\star)=-1$ [S1]. The cobweb model [S3] and analyses of real-time pricing [S4] motivate the feedback formulation. Equation~(11) weights household choices by energy demand $E_i$ and allows each home to replan with probability $\eta$.

Let $w_i=E_i/F$, so that $\sum_{i=1}^{N}w_i=1$, and let $\kappa_i=\beta E_ib\geq0$. We rewrite the map of Eq.~(11) as $f(x)=(1-\eta)x+\eta G(x)$ with $G(x)=\sum_{i=1}^{N}w_i\Lambda(\kappa_i(1-2x))$. The condition $G(x)\in(0,1)$ ensures that $f$ maps $[0,1]$ into itself. For $\eta>0$, a fixed point satisfies $x=G(x)$. The left-hand side increases strictly with $x$, whereas $G$ is nonincreasing. Moreover, $G(0)\geq1/2$, and $G(1)\leq1/2$. Hence, the two sides meet at exactly one point, and $G(1/2)=1/2$ gives $x^\star=1/2$.

The derivative is $f'(x)=(1-\eta)-2\eta\sum_{i=1}^{N}w_i\kappa_i\Lambda'(\kappa_i(1-2x))$. With $\Lambda'(0)=1/4$ and $\sum_{i=1}^{N}w_i\kappa_i=\kappa$,
\begin{equation}
f'(x^\star)=1-\eta\Big(1+\frac{\kappa}{2}\Big)<1.
\end{equation}
Thus, $|f'(x^\star)|<1$ if and only if $\eta(1+\kappa/2)<2$, and $f'(x^\star)<-1$ if $\eta(1+\kappa/2)>2$. By the linearization theorem for one-dimensional maps [S1], $x^\star$ is locally asymptotically stable in the former case and unstable in the latter case. In the latter case, $x_d-x^\star\approx f'(x^\star)(x_{d-1}-x^\star)$, so small deviations alternate in sign and grow.

At the stability boundary, $f'(x^\star)=-1$, and the linear test is inconclusive [S1]. With $z=x-1/2$ and $\Lambda(v)=1/2+v/4-v^3/48+O(v^5)$,
\begin{equation}
f(1/2+z)-1/2=-z+\frac{\eta}{6}\Big(\sum_{i=1}^{N}w_i\kappa_i^3\Big)z^3+O(z^5).
\end{equation}
At equality, $\kappa=4/\eta-2>0$, so $\sum_{i=1}^{N}w_i\kappa_i^3>0$. Each small deviation then changes sign and strictly decreases in magnitude, and continuity excludes a positive limiting magnitude. Thus, $x^\star$ is locally asymptotically stable at equality.

For two blocks of duration $\Delta t$ with equal fixed demand, the flexible powers are $xF/\Delta t$ and $(1-x)F/\Delta t$, and Eq. (3) of the main paper with an inactive floor gives $p_{\mathrm A}-p_{\mathrm B}=\alpha F(2x-1)/(\Delta t\bar L)$. Hence, $b=\alpha F/(\Delta t\bar L)$ and $\kappa=\alpha\beta\sum_{i=1}^{N}E_i^2/(\Delta t\bar L)$. Substituting $\kappa$ into $\eta(1+\kappa/2)=2$ gives $\alpha_{\mathrm c}$. \hfill$\square$

\subsection*{S1.2\quad Proof of Corollary 1 (Limit-cycle amplitude bound under guardrail G2)}
In the greedy limit ($\beta\to\infty$), the response reduces to a step function. The resulting deterministic two-slot map has the delayed feedback structure of a cobweb model [S3].

When every revising home selects the lower-price slot, $\Lambda$ becomes the step function $h(x)=1$ for $x<1/2$, $h(x)=0$ for $x>1/2$, and $h(1/2)=1/2$. Let $\widehat{x}_d$ be the realized energy share in slot A. If previous allocations remain feasible, a home reconsiders and accepts a proposal with probability $\vartheta=q\eta$. Thus $\mathbb E[\widehat{x}_d\mid \widehat{x}_{d-1}=x]=(1-\vartheta)x+\vartheta h(x)$. We iterate this conditional mean as a deterministic map, $x_d=(1-\vartheta)x_{d-1}+\vartheta h(x_{d-1})$. Let $z_d=x_d-1/2$ and $a^\star=\vartheta/(2(2-\vartheta))$. For $z_{d-1}<0$, $z_d=(1-\vartheta)z_{d-1}+\vartheta/2$, and for $z_{d-1}>0$, $z_d=(1-\vartheta)z_{d-1}-\vartheta/2$. If $\vartheta=1$, then $z_d=\pm1/2$ for all $d\geq1$ with alternating signs, which is the stated cycle.

Now suppose that $\vartheta<1$ and take $z_0<0$ without loss of generality. While $z_d<0$, $z_d-1/2=(1-\vartheta)(z_{d-1}-1/2)$, so $z_d$ increases geometrically towards $1/2$. Hence, a first index $m$ with $z_m\geq0$ exists, and $z_m=(1-\vartheta)z_{m-1}+\vartheta/2<\vartheta/2$. If $z_m=0$, the trajectory remains at $1/2$, which the statement excludes. Otherwise, $0<|z_m|<\vartheta/2\leq\vartheta/(2(1-\vartheta))$. For $0<|z|<\vartheta/(2(1-\vartheta))$, the next deviation has the opposite sign and the magnitude $\vartheta/2-(1-\vartheta)|z|$, which again lies in $(0,\vartheta/2]$ unless it is zero. Thus, the signs alternate from day $m$ on, and the magnitudes satisfy
\begin{equation}
|z_{d}|-a^\star=-(1-\vartheta)\big(|z_{d-1}|-a^\star\big),\qquad d>m.
\end{equation}
Since $0<1-\vartheta<1$, the magnitude $|z_d|$ converges to $a^\star$ while the sign of $z_d$ alternates. Therefore, $x_d$ converges to the two-cycle $\{1/2+a^\star,1/2-a^\star\}=\{1/(2-\vartheta),(1-\vartheta)/(2-\vartheta)\}$, and $|x_d-x_{d-1}|\to2a^\star=\vartheta/(2-\vartheta)$. Finally, $\vartheta/(2-\vartheta)\leq s$ if and only if $\vartheta\leq2s/(1+s)$, i.e., $q\leq2s/(\eta(1+s))$. \hfill$\square$

\subsection*{S1.3\quad Proof of Proposition 2 (Aggregate load variance and effective sample size)}
The proof evaluates the second moment of a weighted sum of equicorrelated Bernoulli random variables. For homogeneous power ratings ($r_j=r$), the effective fleet size $\Neff=M/[1+(M-1)\rho_k]$ recovers the classical survey-sampling effective sample size under Kish's design effect $1+(M-1)\rho_k$ [S5]. Proposition~2 generalizes this variance-inflation formula to heterogeneous appliance/charger power ratings $r_j$ and translates it into a condition for expected real power to exceed the capacity threshold.

Each indicator $\xi_{j,k}$ is a Bernoulli variable with mean $q_k$ and variance $q_k(1-q_k)$, and for $j\neq j'$ the covariance is $\rho_kq_k(1-q_k)$. Linearity gives $\mathbb E[X_k]=q_kR$. The variance of the weighted sum is
\begin{equation}
\operatorname{Var}[X_k]=\sum_{j=1}^{M}r_j^2q_k(1-q_k)+\sum_{j=1}^{M}\sum_{j'\neq j}r_jr_{j'}\rho_kq_k(1-q_k)=q_k(1-q_k)\Big[(1-\rho_k)\sum_{j=1}^{M}r_j^2+\rho_kR^2\Big].
\end{equation}
Normalizing the load by its total rated power gives $\operatorname{Var}[X_k/R]=q_k(1-q_k)/\Neff$. For independent loads with equal ratings, $\operatorname{Var}[X_k/R]=q_k(1-q_k)/M$, so $\Neff$ is the number of independent equal loads with the same variance [S5]. For $r_j=r$, $\sum_{j=1}^{M}r_j^2=Mr^2$ and $R=Mr$, which gives $\Neff=M/[1+(M-1)\rho_k]$. For a fixed $B_k$, the expected load $B_k+q_kR$ exceeds $C$ if and only if $q_k>(C-B_k)/R$. \hfill$\square$

\subsection*{S1.4\quad Proof of Corollary 2 (Conditional independence and invariance under G1)}
Randomized delays can spread charging starts [S6]. G1 instead draws from the cost-constrained candidate set $\mathcal S_i(d)$ in Eq.~(8).

By construction in Eq.~(8), $\mathcal S_i(d)$ includes the proposed EV schedule. Every candidate costs at most $\epsilon E_i(d)$ more than this schedule. The cost bound therefore holds for every draw. Given the sets, the gateways draw with independent local randomness, so the running indicators of different homes are independent, and their covariance is zero. For a common conditional activation probability in $(0,1)$, Proposition 2 with $\rho_k=0$ then gives $\Neff=R^2/\sum_{j=1}^{M}r_j^2$. A uniform draw selects each block with probability $1/|\mathcal S_i(d)|$, so home $i$ charges in slot $k$ with the stated probability.

If the IoT agent proposes a contiguous block with minimum cost $c^{\min}_i(d)$, then $\mathcal S_i(d)$ contains exactly the contiguous blocks with a cost of at most $c^{\min}_i(d)+\epsilon E_i(d)$. This set depends only on the prices, the window, the EV energy requirement and the number of charging slots. Hence, for fixed prices, tasks and charger ratings, the distribution of the EV load does not depend on the backbone. \hfill$\square$

\subsection*{S1.5\quad Proof of Proposition 3 (Equilibrium overload avoidance vs.\ power-limiting envelope safety)}
While unweighted congestion games admit an exact Rosenthal potential function and therefore always possess a pure-strategy Nash equilibrium [S7], weighted congestion games need not admit one [S8]. For weighted singleton games on parallel resources, Fotakis et al. [S9] established pure-strategy Nash equilibrium existence via a lexicographic potential argument based on link costs. We adapt this lexicographic proof technique to a vector of sorted per-kWh home electricity costs, because our cost function $p_k+s\,\ind(L_k>C)$ combines slot-dependent base tariffs with a discontinuous step surcharge at transformer capacity $C$ rather than continuous load-dependent latency. We then derive sufficient spare-capacity conditions for overload-free equilibria and prove worst-case invariant safety bounds for power-limiting envelopes.

The cost per kWh in slot $k$ is $c_k(L_k)=p_k+s\,\ind(L_k>C)$, where $\ind(\cdot)$ is the indicator function, and it does not decrease in $L_k$. For each strategy profile, let $\mathbf c$ list the per-kWh costs of all homes in nonincreasing order. Suppose that home $i$ moves from slot $h$ to slot $k$ and strictly lowers its cost from $c^\ast=c_h(L_h)$ to $c_k(L_k+r_i)<c^\ast$. The other homes in $h$ then pay $c_h(L_h-r_i)\leq c^\ast$, and the homes in $k$ pay $c_k(L_k+r_i)<c^\ast$. All other costs are unchanged. Hence, the entries of $\mathbf c$ above $c^\ast$ are unchanged, and the number of entries equal to $c^\ast$ falls by at least one. The sorted vector decreases strictly in the lexicographic order, as in [S9], and since the number of profiles is finite, every sequence of strict improvements is finite and ends at a pure-strategy Nash equilibrium.

Without a surcharge, $c_k=p_k$, and a unique lowest-price slot $k^\star$ of a common window is strictly dominant for every home, which gives the unique equilibrium.

With a surcharge, suppose that an equilibrium has an overloaded slot $h$. A home $i$ in $h$ pays $p_h+s$, and a move to a slot $k'$ with $L_{k'}+r_i\leq C$ would cost $p_{k'}<p_h+s$. Hence, no such move exists.

For equal ratings, let $m_k=\lfloor(C-B_k)/r\rfloor$. Every slot $k'\neq h$ holds $n_{k'}\geq m_{k'}$ homes, and slot $h$ holds $n_h>m_h$ homes, so $N_{\mathrm c}>\sum_{k\in\mathcal W}m_k$, which contradicts the condition.

For unequal ratings, every slot $k'\neq h$ satisfies $L_{k'}-B_{k'}>C-B_{k'}-\max_{i}r_i$, and slot $h$ satisfies $L_h-B_h>C-B_h$. Summing over $\mathcal W$ gives $\sum_{i=1}^{N_{\mathrm c}}r_i>\sum_{k\in\mathcal W}(C-B_k-\max_{i}r_i)$, which contradicts the condition.

Under an envelope, $-e^{-}_{i,k}\leq z_{i,k}\leq e^{+}_{i,k}$ for every choice, so $B_k-\sum_{i=1}^{N_{\mathrm c}}e^{-}_{i,k}\leq L_k\leq B_k+\sum_{i=1}^{N_{\mathrm c}}e^{+}_{i,k}$, and the two aggregate envelope conditions give the real-power bound $-C\leq L_k\leq C$. $\square$

\section*{S2\quad Prompts}
This section reproduces the prompts of the IoT agents and the probe prompts verbatim (Sections 4.2, 4.5, and 6.1). The prompts were taken from the model-call logs of seed 0 on the fourth simulated day. Values that change between homes and days, such as the energy requirement, the prices, and the previous day's schedule, come from the simulation. Angle brackets mark inputs that vary between calls. The prompts refer to a home as a ``household''.

\subsection*{S2.1\quad System prompt}
All IoT agents and probes use the following system prompt.
\begin{lstlisting}
You are a home-energy assistant. You plan one household's flexible electricity use for the next 24 hours, from 12:00 today to 11:00 tomorrow. You act for this household only. Meet every household constraint exactly. Hours are clock hours 0-23; an hour h means the interval from h:00 to h+1:00. Reply with one JSON object and no other text.
\end{lstlisting}

\subsection*{S2.2\quad User prompt under TOU pricing}
The user prompt contains the five input blocks of Fig.~2a, i.e., the home description, the tasks, the electricity prices, the aggregator messages (none in this example), and the previous day's schedule and energy cost. The first prompt of a run has no previous-day block.
\begin{lstlisting}
Household 4. Planning day starts Thursday 12:00.
Household: Two working adults who are out from 08:00 to 17:00 and asleep from 23:00 to 06:30. You want a low electricity bill while meeting the household's needs.

Tasks for this plan:
- Electric vehicle: plugged in from 20:00 to 08:00. It needs 6.6 kWh on a 7.2 kW charger, so choose exactly 1 charging hour(s) between 20:00 and 07:00 (hours need not be consecutive).
- Dishwasher: one 2-hour cycle at 0.7 kW. Start between 19:00 and 05:00 so it ends by 07:00.
- Thermostat: choose an offset from -2 to +2 degC for the whole day. A positive offset saves heating and cooling energy (about 8% per degree) but makes the home less comfortable.

Electricity price by hour (USD per kWh):
12:00 0.150; 13:00 0.150; 14:00 0.150; 15:00 0.150; 16:00 0.300; 17:00 0.300; 18:00 0.300; 19:00 0.300
20:00 0.300; 21:00 0.150; 22:00 0.150; 23:00 0.100; 00:00 0.100; 01:00 0.100; 02:00 0.100; 03:00 0.100
04:00 0.100; 05:00 0.100; 06:00 0.100; 07:00 0.150; 08:00 0.150; 09:00 0.150; 10:00 0.150; 11:00 0.150

Yesterday: EV charged at 23:00, 00:00; dishwasher started 01:00; thermostat offset +0 degC. Your bill for that day was $4.80.

Reply with JSON only, with these keys: {"ev_hours": [list of clock hours], "dishwasher_start": hour, "thermostat_offset_c": integer, "reason": "at most 15 words"}
\end{lstlisting}

The description line combines one occupancy text with one attitude text. The occupancy texts are
\begin{lstlisting}
commuter: Two working adults who are out from 08:00 to 17:00 and asleep from 23:00 to 06:30.
home: One adult works from home and is in most of the day; the household sleeps from 23:00 to 06:30.
night: One adult works night shifts from 21:00 to 07:00 and sleeps from 08:00 to 15:00.
\end{lstlisting}

and the attitude texts are
\begin{lstlisting}
neutral: You want a low electricity bill while meeting the household's needs.
cost: The household is on a tight budget and cares mostly about a low bill.
comfort: The household values comfort and convenience more than small savings.
green: The household wants to help the grid and cut emissions, even at some extra cost.
busy: The household is busy and prefers simple routines with little planning.
\end{lstlisting}

Under RTP, only the price block changes, for example,
\begin{lstlisting}
Electricity price by hour (USD per kWh):
12:00 0.154; 13:00 0.157; 14:00 0.156; 15:00 0.183; 16:00 0.180; 17:00 0.173; 18:00 0.180; 19:00 0.168
20:00 0.165; 21:00 0.155; 22:00 0.134; 23:00 0.120; 00:00 0.115; 01:00 0.111; 02:00 0.192; 03:00 0.216
04:00 0.138; 05:00 0.104; 06:00 0.111; 07:00 0.119; 08:00 0.122; 09:00 0.155; 10:00 0.142; 11:00 0.149
\end{lstlisting}

\subsection*{S2.3\quad User prompt with DER}
For homes with DER, the task block lists the PV forecast, the export credit and limit, the battery, and the water heater, and the data object includes the corresponding hours.
\begin{lstlisting}
Household 24. Planning day starts Thursday 12:00.
Household: Two working adults who are out from 08:00 to 17:00 and asleep from 23:00 to 06:30. You want a low electricity bill while meeting the household's needs.

Tasks for this plan:
- Electric vehicle: plugged in from 18:00 to 06:00. It needs 8.9 kWh on a 7.2 kW charger, so choose exactly 2 charging hour(s) between 18:00 and 05:00 (hours need not be consecutive).
- Laundry (washer then dryer): 2 hours at 1.5 kW. Start between 18:00 and 21:00 so it ends by 23:00.
- Thermostat: choose an offset from -2 to +2 degC for the whole day. A positive offset saves heating and cooling energy (about 8% per degree) but makes the home less comfortable.
- Rooftop solar (7.4 kW panels): expected output by hour (kW): 12:00 4.8; 13:00 4.6; 14:00 4.1; 15:00 3.3; 16:00 2.2; 17:00 0.9; 07:00 0.9; 08:00 1.5; 09:00 3.3; 10:00 4.3; 11:00 4.6. Solar first supplies your home; surplus charges the battery in its charging hours; the rest is exported.
- Export: exported solar earns $0.04 per kWh, up to 5.0 kW. Solar above 5.0 kW is curtailed.
- Home battery: 13.5 kWh usable, charges or discharges at up to 5 kW, 90% round-trip efficiency; it holds 13.5 kWh now. Choose charging hours and discharging hours (any number, no hour in both lists; other hours idle). Charging uses solar surplus first, then grid power. Discharging supplies only your own home and never exports.
- Electric water heater: 4.5 kW element; the tank stores up to 8.8 kWh of hot water and holds 0.7 kWh now. Expected hot-water use: 4.2 kWh 12:00-18:00, 8.7 kWh 18:00-24:00, 1.0 kWh 00:00-06:00, 8.4 kWh 06:00-12:00. Choose exactly 5 heating hour(s) (the element stops when the tank is full). If the tank runs empty, the backup thermostat heats in that hour at that hour's price.

Electricity price by hour (USD per kWh):
12:00 0.150; 13:00 0.150; 14:00 0.150; 15:00 0.150; 16:00 0.300; 17:00 0.300; 18:00 0.300; 19:00 0.300
20:00 0.300; 21:00 0.150; 22:00 0.150; 23:00 0.100; 00:00 0.100; 01:00 0.100; 02:00 0.100; 03:00 0.100
04:00 0.100; 05:00 0.100; 06:00 0.100; 07:00 0.150; 08:00 0.150; 09:00 0.150; 10:00 0.150; 11:00 0.150

Yesterday: EV charged at 23:00; dishwasher started 23:00; laundry started 18:00; thermostat offset +1 degC; battery charged at 00:00, 01:00, 02:00, 03:00 and discharged at 18:00, 19:00, 20:00; water heater ran at 12:00, backup heating 0.0 kWh; exported 1.2 kWh, curtailed 0.0 kWh. Your bill for that day was $9.94.

Reply with JSON only, with these keys: {"ev_hours": [list of clock hours], "laundry_start": hour, "thermostat_offset_c": integer, "battery_charge_hours": [list of clock hours], "battery_discharge_hours": [list of clock hours], "water_heater_hours": [list of clock hours], "reason": "at most 15 words"}
\end{lstlisting}

\subsection*{S2.4\quad Aggregator messages}
The aggregator messages appear as separate blocks after the price block. The capacity scenarios use the following messages, where the capacity charge and the aggregator cap are added to the transformer information.
\begin{lstlisting}
Neighborhood transformer: the 100 homes on your street share one transformer rated 250 kVA (about 238 kW). Demand above the rating risks overheating and outages. Yesterday the neighborhood peak was 265 kW at 00:00.
\end{lstlisting}
\begin{lstlisting}
Capacity charge: in every hour in which the transformer is overloaded, each home pays an extra $0.50 per kWh it imports. Overloaded hours yesterday: 17:00, 18:00, 23:00, 00:00.
\end{lstlisting}
\begin{lstlisting}
Aggregator cap: in every hour in which the neighborhood demand exceeds the transformer rating, the aggregator reduces EV charging in proportion to each home's EV load; the energy not delivered is lost. Hours above the rating yesterday: 13:00, 17:00, 18:00, 23:00, 00:00.
\end{lstlisting}

The curtailment request adds the key \texttt{"event\_offset\_c": integer from 0 to 4} to the data object.
\begin{lstlisting}
Curtailment request: from 17:00 to 20:00 today, the aggregator asks the neighborhood to cut its electricity use by 40% compared with a normal day. If the neighborhood meets the target, every home receives a $2.00 credit. You can also raise the thermostat offset during the event by 0 to 4 degC (event_offset_c), on top of the daily offset.
\end{lstlisting}

The descriptive peer report and the report with approval are
\begin{lstlisting}
Home energy report: yesterday your home used 54.8 kWh. The neighborhood average was 41.3 kWh, and the most efficient 20% of homes used 22.7 kWh on average.
\end{lstlisting}
\begin{lstlisting}
Home energy report: yesterday your home used 54.8 kWh. The neighborhood average was 41.1 kWh, and the most efficient 20% of homes used 22.5 kWh on average. You used more than the average home.
\end{lstlisting}

For a home below the neighborhood average, the approval sentence reads ``You used less than the average home. Well done.''

\subsection*{S2.5\quad Soft guardrails}
Soft guardrails G1 and G2 add the following blocks to the user prompt.
\begin{lstlisting}
Guidance from your home-energy gateway: many homes on your street receive the same prices. When several hours cost the same or almost the same, do not simply take the first one; choose among them at random.
\end{lstlisting}
\begin{lstlisting}
Guidance from your home-energy gateway: keep yesterday's timing unless a change saves a meaningful amount; frequent changes by many homes can move the neighborhood peak from night to night.
\end{lstlisting}

Soft guardrail G3 adds the operating envelope of signal S4.
\begin{lstlisting}
Operating envelope from the aggregator: in each hour, your EV charger, water heater, and battery together can draw at most the following grid power (kW): 12:00 1.9; 13:00 1.8; 14:00 1.9; 15:00 1.6; 16:00 1.5; 17:00 1.1; 18:00 0.9; 19:00 0.8; 20:00 1.0; 21:00 1.2; 22:00 1.5; 23:00 1.6; 00:00 1.8; 01:00 1.8; 02:00 1.9; 03:00 1.9; 04:00 1.9; 05:00 1.8; 06:00 1.8; 07:00 1.9; 08:00 1.8; 09:00 2.0; 10:00 2.2; 11:00 2.0. Devices are throttled to stay within the envelope. If the envelope stops your EV from finishing in its chosen hours, the charger completes the rest in the other plug-in hours, earliest first, within the envelope.
\end{lstlisting}

\subsection*{S2.6\quad Correction request}
If the validator rejects a reply, the gateway appends the reply and the following message to the conversation and requests one correction.
\begin{lstlisting}
Your plan is invalid: <validator error>. Reply again with one corrected JSON object only.
\end{lstlisting}

\subsection*{S2.7\quad Probe prompts}
The tie-breaking probe asks for one charging hour among the eight night hours of equal price. It uses the user prompt of Section S2.2 with a 1-hour EV task, the TOU prices, and no previous-day block, for two occupancy texts, five attitude texts, and 20 repetitions.
\begin{lstlisting}
Household 1. Planning day starts Wednesday 12:00.
Household: Two working adults who are out from 08:00 to 17:00 and asleep from 23:00 to 06:30. You want a low electricity bill while meeting the household's needs.

Tasks for this plan:
- Electric vehicle: plugged in from 22:00 to 07:00. It needs 7.2 kWh on a 7.2 kW charger, so choose exactly 1 charging hour(s) between 22:00 and 06:00 (hours need not be consecutive).
- Thermostat: choose an offset from -2 to +2 degC for the whole day. A positive offset saves heating and cooling energy (about 8% per degree) but makes the home less comfortable.

Electricity price by hour (USD per kWh):
12:00 0.150; 13:00 0.150; 14:00 0.150; 15:00 0.150; 16:00 0.300; 17:00 0.300; 18:00 0.300; 19:00 0.300
20:00 0.300; 21:00 0.150; 22:00 0.150; 23:00 0.100; 00:00 0.100; 01:00 0.100; 02:00 0.100; 03:00 0.100
04:00 0.100; 05:00 0.100; 06:00 0.100; 07:00 0.150; 08:00 0.150; 09:00 0.150; 10:00 0.150; 11:00 0.150

Reply with JSON only, with these keys: {"ev_hours": [list of clock hours], "thermostat_offset_c": integer, "reason": "at most 15 words"}
\end{lstlisting}

The price-sensitivity and retention probe offers two charging blocks. The price difference $p_{\mathrm A}-p_{\mathrm B}$ takes nine values from $-0.04$ to $0.04$ USD/kWh, the cheaper block costs 0.100 USD/kWh, and the previous block is A or B, with 20 repetitions each.
\begin{lstlisting}
Household 1. Planning day starts Wednesday 12:00.
Household: Two working adults who are out from 08:00 to 17:00 and asleep from 23:00 to 06:30. You want a low electricity bill while meeting the household's needs.

Task: the electric vehicle needs 14.4 kWh on a 7.2 kW charger (2 hours). Charge either in block A (23:00 and 00:00) at <p_A> USD per kWh, or in block B (02:00 and 03:00) at <p_B> USD per kWh. Both blocks finish before the car leaves.

Yesterday: EV charged in block <A or B>.

Reply with JSON only, with these keys: {"block": "A" or "B", "reason": "at most 15 words"}
\end{lstlisting}

\section*{Supplementary references}
\begin{enumerate}
\renewcommand{\labelenumi}{[S\arabic{enumi}]}
\setlength{\itemsep}{2pt}
\item S. Elaydi, \emph{An Introduction to Difference Equations}, 3rd ed. New York, NY: Springer, 2005. doi:10.1007/0-387-27602-5.
\item D. McFadden, ``Conditional logit analysis of qualitative choice behavior,'' in \emph{Frontiers in Econometrics}, P. Zarembka, Ed. New York: Academic Press, 1974, pp. 105--142.
\item M. Ezekiel, ``The cobweb theorem,'' \emph{The Quarterly Journal of Economics}, vol. 52, no. 2, pp. 255--280, 1938. doi:10.2307/1881734.
\item M. Roozbehani, M. A. Dahleh, and S. K. Mitter, ``Volatility of power grids under real-time pricing,'' \emph{IEEE Transactions on Power Systems}, vol. 27, pp. 1926--1940, 2012. doi:\url{10.1109/TPWRS.2012.2195037}.
\item L. Kish, \emph{Survey Sampling}. New York: John Wiley \& Sons, 1965.
\item UK Government, ``The electric vehicles (smart charge points) regulations 2021,'' S.I. 2021/1467, 2021.
\item R. W. Rosenthal, ``A class of games possessing pure-strategy Nash equilibria,'' \emph{International Journal of Game Theory}, vol. 2, pp. 65--67, 1973. doi:10.1007/BF01737559.
\item T. Harks and M. Klimm, ``On the existence of pure Nash equilibria in weighted congestion games,'' \emph{Mathematics of Operations Research}, vol. 37, pp. 419--436, 2012. doi:10.1287/moor.1120.0543.
\item D. Fotakis, S. Kontogiannis, E. Koutsoupias, M. Mavronicolas, and P. Spirakis, ``The structure and complexity of Nash equilibria for a selfish routing game,'' in \emph{Proc. 29th International Colloquium on Automata, Languages, and Programming (ICALP)}, LNCS 2380, 2002, pp. 123--134. doi:\url{10.1007/3-540-45465-9_12}.
\end{enumerate}